\documentclass[10pt,twocolumn,letterpaper]{article}
\usepackage[pagenumbers]{cvpr}
\usepackage{fix-cm}
\usepackage[T1]{fontenc}
\usepackage{amsthm}

\usepackage{amsmath,amsfonts}
\usepackage{bm}

\def\eqref#1{equation~\ref{#1}}

\def\1{\bm{1}}

\DeclareMathAlphabet{\mathsfit}{\encodingdefault}{\sfdefault}{m}{sl}
\SetMathAlphabet{\mathsfit}{bold}{\encodingdefault}{\sfdefault}{bx}{n}

\usepackage{tabularx,colortbl,float,needspace,pifont,microtype,booktabs,multirow,stfloats}

\let\origtextsc\textsc
\renewcommand{\textsc}[1]{{\upshape\origtextsc{#1}}}
\newcommand{\method}{\textsc{FastCWM}}

\def\Tabref#1{Table~\ref{#1}}

\usepackage[skins]{tcolorbox}
\definecolor{questionbg}{HTML}{F3EFFA}
\definecolor{questionborder}{HTML}{5E6E7A}
\definecolor{resultours}{HTML}{EFEAFF}
\definecolor{resultstripe}{HTML}{F7F8FA}
\definecolor{resultpurple}{HTML}{5B3FD1}
\newtcolorbox{researchquestion}{colback=questionbg,colframe=questionborder,
 boxrule=0.5pt,arc=3pt,left=6pt,right=6pt,top=4pt,bottom=4pt,fontupper=\itshape}
\definecolor{cvprblue}{rgb}{0.21,0.49,0.74}
\usepackage[pagebackref,breaklinks,colorlinks,allcolors=cvprblue]{hyperref}
\hypersetup{pdftitle={FastCWM: Streaming Code World Models That Learn from Their Own Renders},pdfauthor={Hao Wu, Fan Zhang, Yuqi Li, Yizhou Zhao, Yingli Tian, Linsey Pang, Prakhar Mehrotra, Qingsong Wen, Ming-Hsuan Yang}}
\def\confName{CVPR}
\def\confYear{2027}

\makeatletter
\def\cvprsection{\@startsection {section}{1}{\z@}
   {-7.0pt plus -1.2pt minus -1.2pt}{4.0pt} {\large\bf}}
\def\cvprsubsection{\@startsection {subsection}{2}{\z@}
   {-5.0pt plus -1.2pt minus -1.2pt}{2.6pt} {\elvbf}}
\makeatother

\AtBeginDocument{%
  \setlength{\abovedisplayskip}{4.2pt plus 1.2pt minus 1.2pt}%
  \setlength{\belowdisplayskip}{4.2pt plus 1.2pt minus 1.2pt}%
  \setlength{\abovedisplayshortskip}{2.2pt plus 1pt minus 1pt}%
  \setlength{\belowdisplayshortskip}{3.0pt plus 1pt minus 1pt}%
}

\title{FastCWM: Streaming Code World Models That Learn from Their Own Renders}
\author{%
\parbox{\dimexpr\textwidth-2\tabcolsep\relax}{\centering
\normalsize
Hao Wu\textsuperscript{1}\quad
Fan Zhang\textsuperscript{2}\quad
Yuqi Li\textsuperscript{3}\quad
Yizhou Zhao\textsuperscript{4}\quad
Yingli Tian\textsuperscript{3}\\[3pt]
Linsey Pang\textsuperscript{5}\quad
Prakhar Mehrotra\textsuperscript{5}\quad
Qingsong Wen\textsuperscript{6}\quad
Ming-Hsuan Yang\textsuperscript{7}\thanks{Corresponding author.}\\[5pt]
\small
\textsuperscript{1}THU\quad
\textsuperscript{2}CUHK\quad
\textsuperscript{3}CCNY\quad
\textsuperscript{4}CMU\quad
\textsuperscript{5}PayPal\quad
\textsuperscript{6}Squirrel Ai\quad
\textsuperscript{7}UC Merced\\[3pt]
\vphantom{\texttt{@}}\smash[b]{\href{mailto:easylearninghao@gmail.com}{\texttt{easylearninghao@gmail.com}}}
}}
\begin{document}
\maketitle
\begin{abstract}
Code world models combine executable scene programs with video diffusion for physically structured simulation, yet existing pipelines compile full scripts before offline rendering. Consequently, mid-stream user edits take minutes and force full prefix recomputation, while open-loop execution prevents the code policy from learning from rendered frames. We introduce \method{}, a chunk-synchronized code world model that allows users to steer a simulation in seconds without re-rendering prefix history and learns from its own rendered feedback. At each $17$-frame causal chunk, a code agent emits compact state-transition patches $\Delta c_t$ over explicit $3$D proxies, while a $4$-step streaming renderer synthesizes matching video frames over a sliding key-value cache so edits branch immediately from cached memory. One-to-one chunk alignment further enables render-in-the-loop learning during offline training, where physical and visual verifiers localize errors to individual patches and resample suffixes from cached states before distilling repairs into single-pass inference. Evaluated on our \textsc{FastCWM-Bench} suite across five rigid-body and articulated domains plus a held-out split, \method{} runs at $0.38\times$ real-time playback pacing ($1.85$\,s per $0.71$\,s chunk on five H$100$ GPUs) while keeping interactive edit latency to $3.73$\,s ($4.3$\,s warm start) and reaching $83.1\%$ task success. We plan to release the model weights and source code.

\end{abstract}
\section{Introduction}
\label{sec:intro}

\begin{figure}[t]
  \vspace*{25.5pt}
  \centering
  \includegraphics[width=\linewidth]{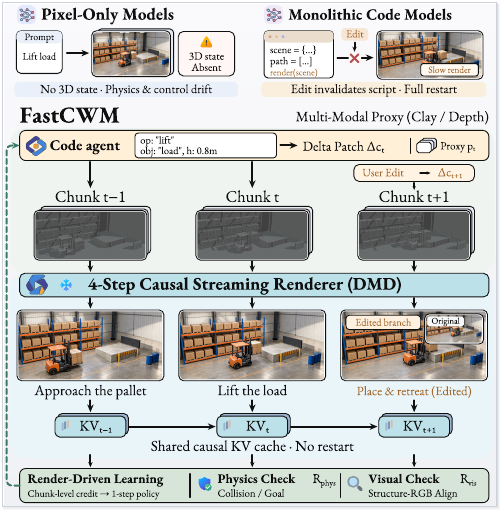}
  \caption{\textbf{\textit{Overview of \method{}.}} Incremental symbolic delta patches, multi-modal proxies, and $4$-step causal streaming rendering synchronize over a shared KV cache to enable restart-free editing and render-in-the-loop policy improvement.}
  \label{fig:teaser}
\end{figure}

Building interactive world models that obey physics, follow user instructions, and render photorealistic video remains central to embodied simulation~\cite{bruce2024genie,cosmos2025}. Pixel-only world models~\cite{wu2024ivideogpt,cosmos2025,valevski2025gamengen,alonso2024diamond,zhang2025matrixgame} predict frames directly in pixel or latent space, offering strong visual fidelity yet lacking explicit $3$D state and suffering physical drift and object interpenetration over long horizons. Code world models enforce structure via executable programs. Symbolic agents such as WorldCoder~\cite{worldcoder}, GIF-MCTS~\cite{gifmcts}, PoE-World~\cite{poeworld}, CWM~\cite{metacwm}, VisualPatchWorld~\cite{visualpatchworld}, and Twin~\cite{twin} learn transition logic in low-dimensional spaces without photorealistic rendering, whereas Code2Worlds-2~\cite{code2worlds2}, StateWorldModels~\cite{stateworldmodels}, and Code World Model~\cite{opencwm} pair $3$D execution with diffusion. Yet interactive simulation demands mid-stream steerability alongside physical consistency, so user edits should take effect within seconds while preserving already rendered prefix video and $3$D state.

Existing render-coupled code world models (\cref{fig:teaser}, top) still separate monolithic script synthesis from offline diffusion rendering, creating two bottlenecks. \emph{First, granularity mismatch blocks responsive editing.} Whole-scene compilation in Code2Worlds-2~\cite{code2worlds2} and turn-based rendering in StateWorldModels~\cite{stateworldmodels} take minutes per rollout, and any mid-stream edit invalidates the full script and forces prefix recomputation. Few-step streaming renderers such as Streaming-CWM~\cite{streamingcwm} and SolarRenderer~\cite{solarrenderer} speed up structure-to-video synthesis~\cite{yin2024dmd2,yin2025causvid}, yet consume pre-recorded proxy videos without online symbolic reasoning. \emph{Second, open-loop decoupling prevents visual credit assignment.} Code decisions occur in symbolic space while rendering artifacts appear only downstream, preventing error attribution to individual steps.

\begin{figure*}[t]
  \centering
  \includegraphics[width=\textwidth]{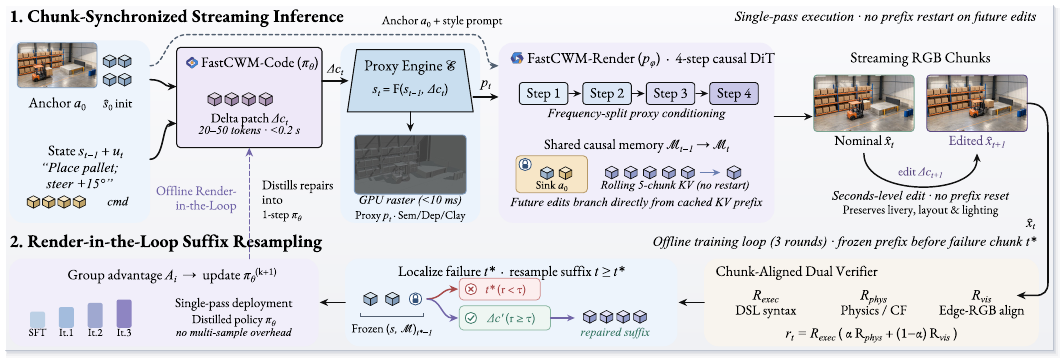}
  \caption{\textbf{\textit{Two-tier closed-loop overview of \method{}.}} In \textbf{(1) Chunk-Synchronized Streaming Inference}, \textsc{FastCWM-Code} emits $\Delta c_t$, $\mathcal{E}$ projects $p_t$, and \textsc{FastCWM-Render} generates $\hat{x}_t$ via a rolling KV cache without restarts, while \textbf{(2) Render-in-the-Loop Suffix Resampling} localizes $t^*$, forks suffixes from $(s, \mathcal{M})_{t^*-1}$, and distills repairs into single-pass policy $\pi_\theta$.}
  \label{fig:overview}
\end{figure*}

We formulate \method{} (\cref{fig:overview}) around synchronizing executable state updates and causal video synthesis at chunk boundaries. As shown in \cref{fig:teaser}, within each $17$-frame chunk $t$, a code agent~\cite{qwen3coder2025} emits a compact transition patch $\Delta c_t$ against a rigid-body and articulated World-DSL, updating $3$D structural proxies $p_t$ in milliseconds (lifting RGB anchor $a_0$ via monocular initialization $\hat{s}_0$ when state is absent), while a $4$-step causal renderer synthesizes chunk $x_t$ over a shared key-value (KV) cache. A shared dense adapter on the frozen sparse-MoE code backbone calibrates continuous $3$D scale, while frequency-split proxy maps and $4$-way parallel decoding cut steady chunk latency to $1.85$\,s without losing context. Two hypotheses organize our study.
\begin{itemize}[leftmargin=1.3em, topsep=2.0pt, itemsep=1.2pt, parsep=0pt]
  \item \textit{Hypothesis 1 (Restart-Free Editing).} Synchronizing incremental code patches with KV-cached rendering enables mid-stream branching without regenerating prefix history, cutting edit latency from minutes to seconds.
  \item \textit{Hypothesis 2 (Localized Learning from Renders).} Chunk-aligned physical and visual verification isolates defects to patches $\Delta c_{t^*}$, enabling suffix-only updates that beat full-trajectory RL and search at equal compute.
\end{itemize}

To test both hypotheses, we build \textsc{FastCWM-Bench} over five rigid-body and articulated domains with counterfactual edit branches and a held-out split disjoint in environments, assets, and prompts, making three core contributions.
\begin{itemize}[leftmargin=1.3em, topsep=2.0pt, itemsep=1.2pt, parsep=0pt]
  \item \textbf{{\textit{Synchronized Code World Modeling}.}} \method{} couples incremental executable $3$D updates with $4$-step shared-cache rendering so mid-stream edits keep prefix state and video history.
  \item \textbf{{\textit{Render-in-the-Loop Policy Learning}.}} Chunk-aligned physical and visual verification localizes suffix resampling to failing patches and distills repairs into single-pass policy inference.
  \item \textbf{{\textit{Benchmark and Controlled Evaluation}.}} We establish \textsc{FastCWM-Bench} with a held-out split, paired counterfactual branches, simulator ground-truth kinematics, and controlled single-variable ablations.
\end{itemize}

\section{Related Work}
\label{sec:related}

\noindent\textbf{\textit{Code World Models.}}
Early interactive neural world models including Genie~\cite{bruce2024genie}, Genie~$2$~\cite{parkerholder2024genie2}, iVideoGPT~\cite{wu2024ivideogpt}, Cosmos~\cite{cosmos2025}, GameNGen~\cite{valevski2025gamengen}, DIAMOND~\cite{alonso2024diamond}, Oasis~\cite{oasis2024}, and Matrix-Game~\cite{zhang2025matrixgame} predict future frames in pixel or latent space without explicit $3$D state, drifting over long horizons. Programmatic agents such as WorldCoder~\cite{worldcoder}, GIF-MCTS~\cite{gifmcts}, PoE-World~\cite{poeworld}, CWM~\cite{metacwm}, VisualPatchWorld~\cite{visualpatchworld}, and Twin~\cite{twin} learn symbolic transitions without photorealistic rendering. Bridging language planning and video diffusion, LVD~\cite{lian2024lvd}, VideoDirectorGPT~\cite{lin2023videodirectorgpt}, and GPT$4$Motion~\cite{lv2024gpt4motion} script layouts or Blender scenes for offline synthesis, while Code2Worlds-2~\cite{code2worlds2}, StateWorldModels~\cite{stateworldmodels}, and Code World Model~\cite{opencwm} pair $3$D proxies with diffusion, yet compile offline scripts and restart on edits. \method{} instead aligns incremental patches with causal video synthesis.

\vspace{0.6pt}
\noindent\textbf{\textit{Streaming Video Rendering.}}
Bidirectional renderers including Wan2.2-VACE~\cite{wan2025,jiang2025vace}, control-adapted HunyuanVideo~\cite{kong2024hunyuanvideo}, Cosmos-Transfer2.5~\cite{cosmostransfer2025}, and LongVie~$2$~\cite{longvie2} require $35$--$50$ steps per clip. Diffusion Forcing~\cite{chen2024diffusionforcing}, CausVid~\cite{yin2025causvid}, and Self-Forcing~\cite{huang2025selfforcing} introduce causal attention and distribution matching distillation~\cite{yin2024dmd2}, extended to $4$-step streaming by StreamDiffusionV2~\cite{streamdiffusionv2}, Scope-VACE~\cite{scopevace} (adapting VACE to autoregressive streaming), Streaming-CWM~\cite{streamingcwm}, and SolarRenderer~\cite{solarrenderer}. Sharing causal distillation~\cite{chen2024diffusionforcing,huang2025selfforcing} and MiniMax-H3 Ref2VA~\cite{minimax2026h3} with Streaming-CWM and SolarRenderer, \method{} replaces static proxy inputs with live patches and separates conditioning from systems acceleration.

\vspace{0.6pt}
\noindent\textbf{\textit{Localized Credit Assignment.}}
Iterative filtering and verifier-guided RL, from STaR~\cite{zelikman2022star}, ReST~\cite{gulcehre2023rest}, and DeepSeek-R1~\cite{deepseekr1} to RLVR-World~\cite{wu2025rlvr} and RoboAlign-R1~\cite{wu2026roboalign}, distill search into single-step policies using full-trajectory or terminal rewards. Related step-level process supervision~\cite{lightman2024verify} and VinePPO~\cite{kazemnejad2024vineppo} branch rollouts from intermediate states for localized credit assignment in text reasoning. Without claiming a new RL algorithm, \method{} extends intermediate-state branching to multi-modal world simulation by aligning code patches with rendered chunks to pinpoint failing steps and resample only the remaining suffix from cached state and memory.

\section{Method}
\label{sec:method}

\begin{figure*}[t]
  \centering
  \includegraphics[width=\textwidth]{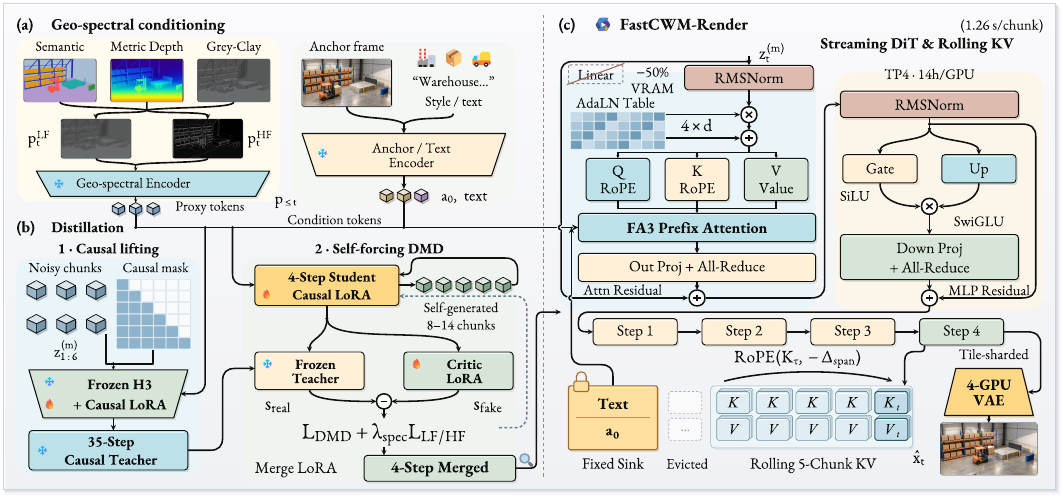}
  \caption{\textbf{\textit{Architecture and distillation of \textsc{FastCWM-Render}.}} \textbf{(a)} Geometric and frequency-split proxies encode causal conditions with anchor and text tokens. \textbf{(b)} Causal diffusion forcing lifts frozen MiniMax-H3 into a $35$-step teacher distilled via self-forcing DMD and spectral loss into a $4$-step student. \textbf{(c)} Merged DiT blocks combine an AdaLN lookup table, TP4 FA3 attention, a $5$-chunk rolling KV cache, an anchor sink for $a_0$, and $4$-GPU tile-sharded parallel VAE decoding.}
  \label{fig:render_arch}
\end{figure*}

\subsection{Chunk-Synchronized Causal Formulation}
\label{sec:method_formulation}

As shown in \cref{fig:overview}, \method{} couples (1) chunk-synchronized streaming inference over shared memory with (2) offline render-in-the-loop suffix resampling over $17$-frame chunks $t \in \{1, \dots, T\}$, advancing joint state $\tilde{s}_t = (s_t, \mathcal{M}_t)$ from $a_0$ and $u_{1:T}$ as
\begin{equation}
\begin{aligned}
& p(x_{1:T}, s_{1:T}, \Delta c_{1:T} \mid u_{1:T}, a_0) = \textstyle\prod_{t=1}^{T} \pi_\theta(\Delta c_t \mid s_{t-1}, u_t) \\
& \cdot \mathbb{I}\big[(s_t, p_t) = \mathcal{E}(s_{t-1}, \Delta c_t)\big]\, p_\phi(x_t, \mathcal{M}_t \mid p_{\le t}, \mathcal{M}_{t-1}, a_0).
\end{aligned}
\label{eq:joint_factorization}
\end{equation}
Conditioned on $\tilde{s}_{t-1}$, chunk transitions depend only on the current state and live command $u_t$. \textsc{FastCWM-Code} $\pi_\theta$ predicts an incremental patch $\Delta c_t$, the rigid-body and articulated geometry engine $\mathcal{E}$ resolves valid states $s_t$ and multi-modal proxies $p_t$, and \textsc{FastCWM-Render} $p_\phi$ synthesizes chunk $x_t$ while updating $\mathcal{M}_t$. When explicit state $s_0$ is unavailable (as on RGB-only benchmarks), monocular initialization $\hat{s}_0 = \mathcal{P}_{\mathrm{init}}(a_0, u_1)$ via SAM~2~\cite{ravi2024sam2} and Video Depth Anything~\cite{chen2025videodepthanything} lifts $a_0$ into initial $3$D primitives.

\vspace{0.6pt}
\noindent\textbf{\textit{Supported Edit Scope.}}
Because $\tilde{s}_{t-1}$ summarizes prior dynamics, \cref{eq:joint_factorization} supports \emph{future-only interactive edits} (waypoint redirects, steering overrides, target switches, or obstacle additions) without modifying prefix $x_{<t}$, whereas retrospective edits contradicting rendered events invalidate $\mathcal{M}_{t-1}$ and require a full prefix recomputation reset.

\subsection{Incremental Patches in \textsc{FastCWM-Code}}
\label{sec:method_code}

\noindent\textbf{\textit{Static Scene Init vs.\ Incremental Delta Patches.}}
To decouple reasoning cost from video duration, our World-DSL separates one-time scene initialization from per-chunk transition operators (\cref{fig:code_arch}a), scoped to rigid-body and articulated kinematics without fluids or deformable fracture. At $t=1$, \textsc{FastCWM-Code} instantiates static geometry, primitives, and camera specs from $s_0$ (or $\hat{s}_0$) and $u_1$, while for $t>1$ or mid-stream edits $\pi_\theta$ emits a compact differential patch $\Delta c_t = \{\mathrm{op}, \mathrm{target}, \mathrm{args}\}$ ($20$--$50$ tokens). Because only active variables are serialized in $s_{t-1}$, emission cost is independent of $T$ and scales linearly with entities (\cref{sec:exp_h1}).

\vspace{0.6pt}
\noindent\textbf{\textit{Shared Kinematic Adapter.}}
Pretrained code backbones lack continuous $3$D metric scale, yet tuning sparse MoE routers or experts risks routing collapse. As shown in \cref{fig:code_arch}b, we freeze all base projections, router gates, and experts in Qwen3-Coder-30B-A3B~\cite{qwen3coder2025}, pairing rank-$r$ attention LoRA~\cite{hu2022lora} with a shared dense residual $B_{\mathrm{st}} A_{\mathrm{st}}$ bypassing the router gates over normalized post-attention states $\bar{h} = \mathrm{RMSNorm}(\tilde{h})$ via
\begin{equation}
  h' = \tilde{h} + \sum_{e \in \mathcal{T}_k(\bar{h})} g_e(\bar{h}) E_e(\bar{h}) + B_{\mathrm{st}} A_{\mathrm{st}} \bar{h},
  \label{eq:moe_bypass}
\end{equation}
where $\mathcal{T}_k(\bar{h}) = \mathrm{TopK}(\mathrm{Softmax}(W_r \bar{h}), k)$ indexes the sparse active experts (training details in \cref{app:protocols}). During execution (\cref{fig:code_arch}c), $\mathcal{E}$ enforces contact constraints to update $s_t = \mathcal{F}_{\mathrm{kin}}(s_{t-1}, \Delta c_t)$ and rasterize $p_t$.

\subsection{Frequency-Split Conditioning and Systems}
\label{sec:method_render}

We separate our rendering methodology into algorithmic conditioning with distillation and systems-level acceleration.

\vspace{0.6pt}
\noindent\textbf{\textit{Frequency-Split Proxy Conditioning and Distillation.}}
Coarse silhouettes suffer luminance drift and edge blur under few-step sampling. As shown in \cref{fig:render_arch}a, we augment semantic, metric depth, and grey-clay proxies with a low- and high-frequency split $\mathcal{F}_{\mathrm{LF/HF}}$ applied strictly to geometric proxy $p_t^{\mathrm{geom}}$ (never RGB) as
\begin{equation}
  p_t^{\mathrm{LF}} = G_\sigma * p_t^{\mathrm{geom}}, \qquad p_t^{\mathrm{HF}} = \big|\nabla_{\mathrm{Lap}}^4\, p_t^{\mathrm{geom}}\big|,
  \label{eq:geo_spectral_cond}
\end{equation}
where $G_\sigma$ is a $2$D Gaussian low-pass ($\sigma=8$\,px) and $\nabla_{\mathrm{Lap}}^4$ is a $4$-neighbor Laplacian. Adapting the frozen $50$-layer, $56$-head MiniMax-H3 Ref2VA DiT~\cite{minimax2026h3} (shared by Streaming-CWM~\cite{streamingcwm} and SolarRenderer~\cite{solarrenderer}), causal diffusion forcing~\cite{chen2024diffusionforcing,streamingcwm} lifts the backbone into a $35$-step teacher, and self-forcing DMD~\cite{yin2024dmd2,huang2025selfforcing} distills a $4$-step student with folded CFG ($\text{NFE}=1$/step) on self-generated rollouts via
\begin{equation}
  \mathcal{L}_{\mathrm{render}} = \mathcal{L}_{\mathrm{DMD}}(s_{\mathrm{real}}, s_{\mathrm{fake}}) + \lambda_{\mathrm{spec}} \mathcal{L}_{\mathrm{LF/HF}}(\hat{x}_t, x_t),
  \label{eq:render_distill}
\end{equation}
with pixel-space loss $\mathcal{L}_{\mathrm{LF/HF}} = \|G_\sigma * \hat{x}_t - G_\sigma * x_t\|_1 + 0.5\,\|\nabla_{\mathrm{Lap}}^4 Y(\hat{x}_t) - \nabla_{\mathrm{Lap}}^4 Y(x_t)\|_1$ (luminance $Y$). Unlike the $35$-step teacher, which accumulates noisy exposure drift, self-forcing rollouts with ground-truth $\mathcal{L}_{\mathrm{LF/HF}}$ align chunk predictions directly to ground-truth target frames.

\vspace{0.6pt}
\noindent\textbf{\textit{Systems Acceleration and Rolling Cache.}}
After merging the student adapter (\cref{fig:render_arch}c), three general systems optimizations accelerate inference without altering weights, namely (1) $4$-way tensor parallelism (TP4) with FA3 prefix attention~\cite{shah2024flashattention3} and tile-sharded VAE decoding, (2) a precomputed AdaLN lookup table over the $4$ noise levels, and (3) a $5$-chunk ($85$-frame, $3.54$\,s) rolling KV window $\mathcal{M}_{t-1}$ using RoPE position shifting~\cite{su2024roformer} alongside a static sink for $a_0$ and text. We keep chunk length $L=17$ to match MiniMax-H3's native latent stride and fix the $5$-chunk window to balance context against the $24.6$\,GiB/GPU budget (numerical checks for AdaLN, RoPE shifting, and FP8 are in \cref{app:protocols}).

\subsection{Render-in-the-Loop Policy Improvement}
\label{sec:method_rsi}

Unlike standard verifier-guided RL or STaR~\cite{zelikman2022star,shao2024deepseekmath} that score entire trajectories only via final outcomes, \method{} uses chunk-level alignment between $\Delta c_t$ and $\hat{x}_t$ to localize errors to individual patches during \emph{offline iterative training}, extending intermediate-state rollout branching~\cite{kazemnejad2024vineppo} and step-level process verification~\cite{lightman2024verify} to multi-modal simulation. For each chunk $t$, a dual verifier scores executability $R_{\mathrm{exec}} \in \{0,1\}$, $3$D physics $R_{\mathrm{phys}}$, and visual alignment $R_{\mathrm{vis}}(\hat{x}_t, p_t, a_0) = 0.4\,\mathrm{EdgeF1} + 0.3\,\mathrm{Sim}_{\mathrm{DINO}} + 0.3\,\mathrm{DOVER}$ in
\begin{equation}
  r_t = R_{\mathrm{exec}}(\Delta c_t)\big(\alpha R_{\mathrm{phys}}(s_t, u_t) \!+\! (1\!-\!\alpha) R_{\mathrm{vis}}(\hat{x}_t, p_t, a_0)\big).
  \label{eq:rsi_reward}
\end{equation}
In training round $k$ (\cref{fig:overview}, \cref{fig:code_arch}c), $\pi_{\theta^{(k)}}$ generates $G$ candidate streams, where failures with $R_{\mathrm{exec}}=0$ or $R_{\mathrm{phys}}<\tau$ exit prior to diffusion to save render compute. Whenever $r_{t^*} < \tau$ at chunk $t^*$, \cref{eq:joint_factorization} forks $G$ suffix continuations over $t \in \{t^*, \dots, T\}$ from cached $(s, \mathcal{M})_{t^*-1}$ without restarting the prefix. Suffix returns $R_i = \frac{1}{T - t^* + 1}\sum_{t=t^*}^{T} r_{i,t}$ and group advantages $A_i = (R_i - \mu_G)/(\sigma_G + \epsilon)$~\cite{shao2024deepseekmath} update $\theta$ with KL regularization against Stage-$1$ $\pi_{\theta^{(0)}}$ ($\beta=0.02$) using
\begin{equation}
\begin{aligned}
\theta^{(k+1)} &= \arg\max_\theta \; \mathbb{E}\Big[\mathbb{I}[A_i > 0]\, A_i \textstyle\sum_{t=t^*}^{T} \log \pi_\theta(\Delta c_{i,t} \\
&\quad \mid s_{i,t-1}, u_{i,t}) - \beta\,\mathbb{D}_{\mathrm{KL}}\big(\pi_\theta \,\|\, \pi_{\theta^{(0)}}\big)\Big].
\end{aligned}
\label{eq:rsi_update}
\end{equation}
At deployment, only the updated policy $\pi_{\theta^{(K)}}$ runs in a single forward pass without multi-candidate rendering.

\section{\textsc{FastCWM-Bench}}
\label{sec:benchmark}

\begingroup
\definecolor{resultink}{HTML}{1E2235}
\definecolor{resultpurple}{HTML}{4A3574}
\definecolor{resultheader}{HTML}{E6E4F2}
\definecolor{resultstripe}{HTML}{F5F6FA}
\definecolor{resultours}{HTML}{ECE6F8}
\definecolor{resultna}{HTML}{8A8FA0}
\definecolor{taggoodfg}{HTML}{1B6B4F}
\definecolor{tagbadfg}{HTML}{922B2B}
\definecolor{gainfg}{HTML}{1C7254}

\newcommand{\bestval}[1]{\textbf{#1}}
\newcommand{\naentry}{\textcolor{resultna}{\textendash}}
\newcommand{\cokon}{\textcolor{taggoodfg}{\ding{51}}}
\newcommand{\cokoff}{\textcolor{tagbadfg}{\ding{55}}}
\newcommand{\resultcategory}[1]{%
  \addlinespace[1.0pt]
  \multicolumn{14}{@{}l}{\rule{0pt}{9.4pt}\textcolor{resultpurple}{\itshape $\blacktriangleright$~#1}}\\[0.3pt]}
\newcommand{\colmetric}[1]{{\fontsize{7.6}{8.8}\selectfont\mbox{#1}}}

\begin{table*}[t]
\centering
\caption{\textbf{\textit{End-to-end comparison across public benchmarks and \textsc{FastCWM-Bench}.}} Bold marks the best value per column. On \textsc{WBench} and \textsc{WM-Bench}, \method{} takes only RGB $a_0$ and estimates $\hat{s}_0 = \mathcal{P}_{\mathrm{init}}(a_0, u_1)$, while on \textsc{FastCWM-Bench} RGB-only $\hat{s}_0$ reaches $78.9\%$ Succ.\ (\Tabref{tab:rsi_ablation}). For \method{} ($5\times$H$100$, $1+4$), warm TTFC is $4.3$\,s ($38$--$43$\,s cold), first edited RGB is $3.73$\,s, and steady chunk is $1.85$\,s. Fixed-hardware controls are in \cref{tab:latency_decomp,tab:render_bench}.}
\label{tab:main_e2e}
\vspace{1pt}
\fontencoding{T1}\fontfamily{EBGaramond-TLF}\fontsize{8.5}{9.8}\selectfont
\color{resultink}
\setlength{\tabcolsep}{0.85pt}
\renewcommand{\arraystretch}{0.91}
\setlength{\aboverulesep}{0.7pt}
\setlength{\belowrulesep}{0.7pt}
\begin{tabularx}{\textwidth}{@{}p{0.183\textwidth}>{\centering\arraybackslash}p{0.020\textwidth}>{\centering\arraybackslash}p{0.058\textwidth}*{8}{>{\centering\arraybackslash}X}>{\centering\arraybackslash}p{0.062\textwidth}>{\centering\arraybackslash}p{0.053\textwidth}>{\centering\arraybackslash}p{0.124\textwidth}@{}}
\toprule[0.95pt]
\rowcolor{resultheader}
\rule{0pt}{10.5pt}\textnormal{Method}
 & \multicolumn{2}{c}{\textnormal{Arch.}}
 & \multicolumn{2}{c}{\textnormal{WBench}}
 & \multicolumn{2}{c}{\textnormal{WM-Bench}}
 & \multicolumn{4}{c}{\textnormal{\textsc{FastCWM-Bench}}}
 & \multicolumn{3}{c@{}}{\textnormal{Quality \& Efficiency}}\\[-0.5pt]
\cmidrule(lr){2-3}\cmidrule(lr){4-5}\cmidrule(lr){6-7}\cmidrule(lr){8-11}\cmidrule(l){12-14}
 & \colmetric{3D} & \colmetric{Edit}
 & \colmetric{Cons.$\uparrow$} & \colmetric{Phys.$\uparrow$}
 & \colmetric{Inst.$\uparrow$} & \colmetric{Phys.$\uparrow$}
 & \colmetric{Exec.$\uparrow$} & \colmetric{CF$\uparrow$} & \colmetric{Succ.$\uparrow$} & \colmetric{Edit$\uparrow$}
 & \colmetric{DOVER$\uparrow$} & \colmetric{TTFC$\downarrow$} & \colmetric{$T_{\mathrm{edit}}^{\mathrm{1st}}$\,(stk)$\downarrow$}\\[-0.5pt]
\midrule[0.55pt]
\resultcategory{Pixel-Only Video World Models (No Explicit 3D State or Mid-Edit Branching)}
\rowcolor{resultstripe} Cosmos-Predict~\cite{cosmos2025} & \cokoff & {\fontsize{7.4}{8.6}\selectfont 2D Roll} & 71.4 & 63.2 & 72.8 & 64.5 & \naentry & 56.2 & 38.5 & 44.0 & 0.521 & 11.4 & 9.8 \\
Hunyuan-GameCraft~\cite{li2025hunyuangamecraft} & \cokoff & {\fontsize{7.4}{8.6}\selectfont 2D Roll} & 74.1 & 65.8 & 75.0 & 66.2 & \naentry & 58.9 & 41.2 & 47.6 & 0.532 & 8.6 & 7.2 \\
\resultcategory{Offline \& Turn-Based Code World Models}
\rowcolor{resultstripe} {\fontsize{7.5}{9.0}\selectfont Code2Worlds-2 w/\,35-Step~\cite{code2worlds2}} & \cokon & {\fontsize{7.4}{8.6}\selectfont Reset} & 70.2 & 73.5 & 73.1 & 74.0 & 81.5 & 76.4 & 65.8 & \naentry & 0.495 & 112.0 & {\fontsize{7.6}{8.8}\selectfont $>$110\,s} \\
StateWorldModels~\cite{stateworldmodels} & \cokon & {\fontsize{7.4}{8.6}\selectfont Turn} & 72.6 & 75.1 & 74.8 & 75.6 & 83.0 & 78.2 & 68.4 & 61.5 & 0.508 & 96.5 & {\fontsize{7.6}{8.8}\selectfont $>$90\,s} \\
\rowcolor{resultstripe} GPT-6 + 35-Step Render & \cokon & {\fontsize{7.4}{8.6}\selectfont Reset} & 79.3 & 78.4 & 81.2 & 79.8 & 91.2 & 84.6 & 77.5 & 74.2 & 0.536 & 194.0 & {\fontsize{7.6}{8.8}\selectfont $>$180\,s} \\
Claude Fable 5.2 + 35-Step & \cokon & {\fontsize{7.4}{8.6}\selectfont Reset} & 78.8 & 77.9 & 80.5 & 79.1 & 90.4 & 83.8 & 76.2 & 73.0 & 0.534 & 186.5 & {\fontsize{7.6}{8.8}\selectfont $>$180\,s} \\
\resultcategory{Same-Backbone Interactive Baseline (with Online Code Policy)}
\rowcolor{resultstripe} {\fontsize{7.2}{8.6}\selectfont\mbox{\textsc{FastCWM-Code}+Solar~\cite{solarrenderer}}} & \cokon & {\fontsize{7.4}{8.6}\selectfont Reset} & 77.5 & 79.2 & 79.4 & 80.1 & 93.8 & 86.5 & 80.4 & \naentry & 0.519 & 101.8 & 97.8 \\
\addlinespace[1.5pt]
\midrule[0.6pt]
\rowcolor{resultours}
\rule{0pt}{11.5pt}\textcolor{resultpurple}{\method{}}
 & \cokon & {\fontsize{7.4}{8.6}\selectfont Live KV}
 & \bestval{82.4} & \bestval{83.7}
 & \bestval{84.1} & \bestval{84.9}
 & \bestval{94.6} & \bestval{88.2} & \bestval{83.1} & \bestval{85.4}
 & \bestval{0.547} & \bestval{4.3} & \bestval{3.73\,(1.85)}\\[1pt]
\addlinespace[1.2pt]
\textcolor{gainfg}{\itshape $\Delta$ vs.\ best base (pp)}
 & \naentry & \naentry
 & \textcolor{gainfg}{+3.1} & \textcolor{gainfg}{+4.5}
 & \textcolor{gainfg}{+2.9} & \textcolor{gainfg}{+4.8}
 & \textcolor{gainfg}{+0.8} & \textcolor{gainfg}{+1.7} & \textcolor{gainfg}{+2.7} & \textcolor{gainfg}{+11.2}
 & \textcolor{gainfg}{+0.011} & \naentry & \naentry\\[0.8pt]
\textcolor{resultpurple}{\itshape $\Delta$ vs.\ Solar (pp)}
 & \naentry & \naentry
 & \textcolor{resultpurple}{+4.9} & \textcolor{resultpurple}{+4.5}
 & \textcolor{resultpurple}{+4.7} & \textcolor{resultpurple}{+4.8}
 & \textcolor{resultpurple}{+0.8} & \textcolor{resultpurple}{+1.7}
 & \textcolor{resultpurple}{+2.7} & \naentry
 & \textcolor{resultpurple}{+0.028} & \textcolor{resultpurple}{$-$97.5\,s} & \textcolor{resultpurple}{$-$94.1\,s}\\[0.5pt]
\bottomrule[0.95pt]
\end{tabularx}
\end{table*}
\endgroup

To evaluate interactive code-to-video world modeling alongside counterfactual edits, we build \textsc{FastCWM-Bench} (\cref{app:benchmark}, \cref{tab:supp_bench}, and \cref{fig:supp_bench_instances}) from CARLA~\cite{dosovitskiy2017carla}, nuScenes~\cite{caesar2020nuscenes}, ManiSkill3~\cite{tao2024maniskill3}, BridgeData V2~\cite{walke2023bridge}, TartanAir~\cite{wang2020tartanair}, Code2Worlds-2~\cite{code2worlds2}, and SolarRenderer~\cite{solarrenderer} across five rigid-body and articulated domains covering driving, manipulation, industrial robotics, gaming, and aerial navigation~\cite{li2025worldmodelbench}. Each instance $\mathcal{X} = (a_0, \{\tau_t\}_{t=1}^{T}, \{\tau'_t\}_{t=t_{\text{edit}}}^{T})$ pairs anchor $a_0$ with $T$ causal $17$-frame chunks $\tau_t = (u_t, \Delta c_t, p_t, x_t)$ and an edit at $t_{\text{edit}}$.

\vspace{0.6pt}
\noindent\textbf{\textit{Verification and Bias Controls.}}
Candidate trajectories pass deterministic rigid-body simulation checks, DINOv2~\cite{oquab2024dinov2}, RAFT~\cite{teed2020raft}, and blind scoring over six criteria $\{g_k\}_{k=1}^{6}$ using Claude Fable $5.2$ (temp.\ $0.0$) via
\begin{equation}
  \mathcal{G}(\mathcal{X}) = \mathbb{I}\Big[\max_{1 \le t \le T} \|\hat{s}_t - s_t\|_2 < \epsilon_{\text{kin}}\Big] \prod_{k=1}^{6} \mathbb{I}\big[g_k(\mathcal{X}) \ge \tau_k\big].
  \label{eq:bench_gate}
\end{equation}
To avoid lock-in, selection bias, and reward hacking, (1) an open-weights Qwen3-VL judge~\cite{qwen3vl2025} reaches $0.93$ rank agreement with the primary judge, (2) pixel-only baselines receive $a_0$ and $u_t$ directly without DSL dependencies, (3) final scoring includes judge-free simulator ground truth (trajectory error and contact or torque violations) and blinded human ratings decoupled from $r_t$, and (4) beyond the $2{,}000$ train and $400$ ID splits, a Held-Out test split of $200$ tasks uses unseen environments, unseen assets, and unfiltered human prompts within the five domains.

\section{Experiments}
\label{sec:experiments}

\begin{figure}[t]
  \centering
  \includegraphics[width=\linewidth]{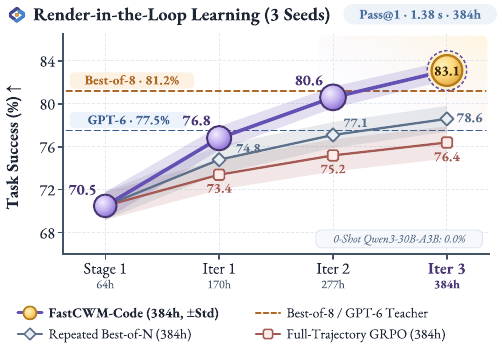}
  \caption{\textbf{\textit{Two-stage progression of \textsc{FastCWM-Code} ($3$ seeds, shaded $\pm$Std) on \textsc{FastCWM-Bench}.}} Stage-$1$ grounds $3$D scale from $0.0\%$ zero-shot success, and three Render-in-the-Loop rounds outpace matched-compute ($384$\,h) Repeated Best-of-$N$ and Full-Trajectory GRPO past GPT-$6$ and test-time Best-of-$8$.}
  \label{fig:rsi_progression}
\end{figure}

We evaluate Hypothesis~$1$ on restart-free editing and streaming efficiency (\cref{tab:main_e2e,tab:latency_decomp,tab:render_bench}, \cref{fig:render_pareto}) and Hypothesis~$2$ on localized learning from renders (\cref{fig:rsi_progression}, \cref{tab:rsi_ablation,tab:domain_ood_phys}).

\subsection{Experimental Setup, Hardware, and Metrics}
\label{sec:exp_setup}

\begingroup
\definecolor{resultink}{HTML}{1E2235}
\definecolor{resultpurple}{HTML}{4A3574}
\definecolor{resultheader}{HTML}{E6E4F2}
\definecolor{resultstripe}{HTML}{F5F6FA}
\definecolor{resultours}{HTML}{ECE6F8}

\begin{table}[t]
\centering
\caption{\textbf{\textit{Stepwise latency across system configurations.}} Starting from an offline $35$-step full-script baseline on the same code policy and MiniMax-H3, each row adds one optimization stage.}
\label{tab:latency_decomp}
\vspace{1pt}
\fontencoding{T1}\fontfamily{EBGaramond-TLF}\fontsize{8.1}{9.4}\selectfont
\color{resultink}
\setlength{\tabcolsep}{1.6pt}
\renewcommand{\arraystretch}{1.02}
\setlength{\aboverulesep}{0.9pt}
\setlength{\belowrulesep}{0.9pt}
\begin{tabularx}{\columnwidth}{@{}p{0.49\columnwidth}>{\centering\arraybackslash}p{0.09\columnwidth}*{3}{>{\centering\arraybackslash}X}@{}}
\toprule[0.9pt]
\rowcolor{resultheader}
\rule{0pt}{10.0pt}\textnormal{Progressive Configuration}
 & \textnormal{GPUs}
 & \textnormal{TTFC$\downarrow$}
 & \textnormal{$T_{\mathrm{edit}}^{\mathrm{first}}$$\downarrow$}
 & \textnormal{Chunk$\downarrow$}\\[-0.4pt]
\midrule[0.55pt]
\rowcolor{resultstripe} Full Script + 35-Step Offline + Cold & 4 & 182.0 & 182.0 & 49.19 \\
+ 4-Step Causal Streaming & 1+1 & 46.2 & 46.2 & 6.84 \\
\rowcolor{resultstripe} + Incremental Delta Patch $\Delta c_t$ & 1+1 & 42.8 & 41.9 & 5.38 \\
+ KV Cache Reuse (No Restart) & 1+1 & 42.8 & 7.95 & 5.38 \\
\rowcolor{resultstripe} + Resident Text Encoder (Warm) & 1+1 & 6.4 & 7.95 & 5.38 \\
\midrule[0.6pt]
\rowcolor{resultours}
\rule{0pt}{10.5pt}\textcolor{resultpurple}{+ TP4 + FA3 + AdaLN Tab + VAE (\method{})}
 & 1+4 & \textbf{4.3} & \textbf{3.73} & \textbf{1.85} \\[0.6pt]
\bottomrule[0.9pt]
\end{tabularx}
\end{table}
\endgroup

\begingroup
\definecolor{resultink}{HTML}{1E2235}
\definecolor{resultpurple}{HTML}{4A3574}
\definecolor{resultheader}{HTML}{E6E4F2}
\definecolor{resultstripe}{HTML}{F5F6FA}
\definecolor{resultours}{HTML}{ECE6F8}
\definecolor{resultna}{HTML}{8A8FA0}
\definecolor{gainfg}{HTML}{1C7254}

\newcommand{\bestval}[1]{\textbf{#1}}
\newcommand{\naentry}{\textcolor{resultna}{\textendash}}
\newcommand{\resultcategory}[1]{%
  \addlinespace[1.1pt]
  \multicolumn{8}{@{}l}{\rule{0pt}{9.4pt}\textcolor{resultpurple}{\itshape $\blacktriangleright$~#1}}\\[0.3pt]}
\newcommand{\colmetric}[1]{{\fontsize{7.8}{9.0}\selectfont\mbox{#1}}}

\begin{table*}[t]
\centering
\caption{\textbf{\textit{Policy optimization and single-variable ablations on \textsc{FastCWM-Bench} ($n=400$ test tasks, $3$ seeds).}} Bold marks the best value per column. Paired $t$-tests on Succ.\ ($n=400$) confirm gains over Best-of-$8$ ($p=0.0070$) and GRPO ($p<10^{-4}$, \cref{app:protocols}).}
\label{tab:rsi_ablation}
\vspace{1pt}
\fontencoding{T1}\fontfamily{EBGaramond-TLF}\fontsize{8.5}{9.8}\selectfont
\color{resultink}
\setlength{\tabcolsep}{2.2pt}
\renewcommand{\arraystretch}{0.91}
\setlength{\aboverulesep}{0.7pt}
\setlength{\belowrulesep}{0.7pt}
\begin{tabularx}{\textwidth}{@{}p{0.345\textwidth}>{\centering\arraybackslash}p{0.088\textwidth}>{\centering\arraybackslash}p{0.095\textwidth}*{2}{>{\centering\arraybackslash}X}>{\centering\arraybackslash}p{0.135\textwidth}*{2}{>{\centering\arraybackslash}X}@{}}
\toprule[0.95pt]
\rowcolor{resultheader}
\rule{0pt}{10.4pt}\textnormal{Policy / Controlled Variant}
 & \textnormal{Mode}
 & \colmetric{Train GPU-h}
 & \colmetric{Exec.$\uparrow$}
 & \colmetric{CF$\uparrow$}
 & \colmetric{Succ.\,(Mean$\pm$Std)$\uparrow$}
 & \colmetric{DOVER$\uparrow$}
 & \colmetric{$T_{\mathrm{code}}\downarrow$}\\[-0.4pt]
\midrule[0.55pt]
\resultcategory{Initialization, Teacher, Search \& Matched-Compute Baselines}
\rowcolor{resultstripe} Qwen3-30B-A3B & 0-Shot & 0 & 45.0 & 65.4 & 0.0$\pm$0.0 & 0.522 & 1.42 \\
GPT-6 Teacher & Teacher & \naentry & 91.2 & 84.6 & 77.5$\pm$1.4 & 0.536 & $>$180 \\
\rowcolor{resultstripe} + Stage-1 Traj.\ Distill (SFT) & SFT & 64 & 89.2 & 79.8 & 70.5$\pm$1.3 & 0.531 & 1.41 \\
Stage-1 + Best-of-8 (Test Search) & Search & 64 & 94.0 & 87.1 & 81.2$\pm$1.1 & 0.542 & 14.5 \\
\rowcolor{resultstripe} Stage-1 + Repeated Best-of-N (Rejection) & Search & 384 & 93.1 & 85.8 & 78.6$\pm$1.2 & 0.538 & 1.40 \\
Full-Trajectory GRPO (Matched Budget) & Full-RL & 384 & 92.0 & 83.4 & 76.4$\pm$1.5 & 0.540 & 1.40 \\
\resultcategory{Clean Single-Variable Component Ablations (at Iteration 3)}
\rowcolor{resultstripe} \emph{w/o} Kinematic Bypass (Frozen Experts) & Ablat. & 384 & 88.1 & 79.6 & 72.8$\pm$1.4 & 0.533 & 1.39 \\
Unfrozen Routed Experts (Full Tune) & Ablat. & 384 & 84.5 & 76.2 & 66.4$\pm$2.1 & 0.528 & 1.43 \\
\rowcolor{resultstripe} Physics-Only Reward (\emph{w/o} $R_{\mathrm{vis}}$) & Ablat. & 384 & 93.8 & 87.4 & 74.0$\pm$1.3 & 0.524 & 1.39 \\
Visual-Only Reward (\emph{w/o} $R_{\mathrm{phys}}$) & Ablat. & 384 & 91.0 & 69.2 & 58.4$\pm$1.8 & 0.544 & 1.40 \\
\rowcolor{resultstripe} \emph{w/o} Local Truncation (Full Resample) & Ablat. & 540 & 91.5 & 82.1 & 75.2$\pm$1.4 & 0.539 & 1.40 \\
\emph{w/o} KL Penalty ($\beta=0$) & Ablat. & 384 & 94.2 & 87.0 & 80.8$\pm$1.6 & 0.541 & \bestval{1.38} \\
\rowcolor{resultstripe} RGB-Only Init ($\hat{s}_0 = \mathcal{P}_{\mathrm{init}}(a_0,u_1)$) & Ablat. & 384 & 91.8 & 84.5 & 78.9$\pm$1.2 & 0.543 & 1.56 \\
\addlinespace[1.4pt]
\midrule[0.6pt]
\rowcolor{resultours}
\rule{0pt}{11.0pt}\textcolor{resultpurple}{\textsc{FastCWM-Code} (Iter 3)}
 & 1-Step
 & 384
 & \bestval{94.6} & \bestval{88.2} & \bestval{83.1$\pm$0.9} & \bestval{0.547} & \bestval{1.38}\\[0.8pt]
\addlinespace[1.0pt]
\textcolor{gainfg}{\itshape $\Delta$ vs.\ Matched Full-Traj.\ GRPO}
 & \naentry & 1.0$\times$
 & \textcolor{gainfg}{+2.6\,pp} & \textcolor{gainfg}{+4.8\,pp} & \textcolor{gainfg}{+6.7\,pp} & \textcolor{gainfg}{+0.007} & \textcolor{gainfg}{$-$1.4\%}\\[0.4pt]
\textcolor{resultpurple}{\itshape $\Delta$ vs.\ Stage-1 SFT}
 & \naentry & +320\,h
 & \textcolor{resultpurple}{+5.4\,pp} & \textcolor{resultpurple}{+8.4\,pp} & \textcolor{resultpurple}{+12.6\,pp} & \textcolor{resultpurple}{+0.016} & \textcolor{resultpurple}{$-$2.1\%}\\[0.5pt]
\bottomrule[0.95pt]
\end{tabularx}
\end{table*}
\endgroup

\noindent\textbf{\textit{Implementation Details and Data Splits.}}
\textsc{FastCWM-Code} adapts Qwen3-Coder-30B-A3B~\cite{qwen3coder2025} ($128$ experts, Top-$8$, $\sim 3$B active) using frozen projections, gates, and experts with rank-$16$ attention and a shared kinematic adapter trained on $2{,}000$ \textsc{FastCWM-Bench} clips. Stage-$1$ SFT uses verified GPT-$6$ rollouts ($64$\,H100\,h), and Stage-$2$ adds three offline rounds ($G=8$, $\alpha=0.5$, $\tau=0.75$, KL $\beta=0.02$, $320$\,H100\,h new for $384$\,H100\,h total, using early physics exit and $672\times384$ previews whose $R_{\mathrm{vis}}$ ranks correlate at $\rho=0.94$ with $1344\times768$). Evaluation covers $400$ ID test tasks, $200$ Held-Out tasks with unseen environments, assets, and prompts, and zero-shot RGB-only \textsc{WBench}~\cite{ying2026wbench} and \textsc{WorldModelBench}~\cite{li2025worldmodelbench} via $\hat{s}_0 = \mathcal{P}_{\mathrm{init}}(a_0, u_1)$. \textsc{FastCWM-Render} distills frozen $50$-layer, $56$-head MiniMax-H3 Ref2VA~\cite{minimax2026h3} from a $35$-step teacher into a $4$-step student ($\lambda_{\mathrm{spec}}=0.2$, $\text{NFE}=1$/step) on $1344\times768$ clips from CARLA, ManiSkill3, BridgeData V2, TartanAir, and Code2Worlds-2, tested at $24$\,fps ($L=17$, $0.71$\,s/chunk) on $5$ H100 $80$\,GB GPUs ($1$ code, $4$ TP4+VAE).

\vspace{0.6pt}
\noindent\textbf{\textit{Baselines and Metrics.}}
We compare against pixel-only Cosmos~\cite{cosmos2025} and Hunyuan-GameCraft~\cite{li2025hunyuangamecraft}, offline/turn-based Code2Worlds-2~\cite{code2worlds2}, StateWorldModels~\cite{stateworldmodels}, GPT-$6$, and Claude Fable $5.2$, multi-step renderers Wan2.2-VACE~\cite{wan2025,jiang2025vace}, control-adapted HunyuanVideo~\cite{kong2024hunyuanvideo} (HunyuanVideo-Ctrl), and Cosmos-Transfer2.5~\cite{cosmostransfer2025}, and $4$-step renderers CausVid~\cite{yin2025causvid}, StreamDiffusionV2~\cite{streamdiffusionv2}, Scope-VACE~\cite{scopevace}, Streaming-CWM~\cite{streamingcwm}, and SolarRenderer~\cite{solarrenderer} on \textsc{PAI-Bench-C}~\cite{zhou2026paibench}. Because $R_{\mathrm{vis}}$ includes DOVER and Edge-F1, we triangulate quality and physics with reward-independent VBench~\cite{huang2024vbench}, external WBench/\textsc{WorldModelBench}, blinded human ratings, and judge-free simulator metrics (executability, collision-free rate CF, trajectory error $\Delta x_{\mathrm{sim}}$ in cm, and contact/torque violations), alongside warm/cold TTFC, $T_{\mathrm{edit}}^{\mathrm{first}}$, chunk latency, and per-GPU/total VRAM usage.

\begingroup
\definecolor{resultink}{HTML}{1E2235}
\definecolor{resultpurple}{HTML}{4A3574}
\definecolor{resultheader}{HTML}{E6E4F2}
\definecolor{resultstripe}{HTML}{F5F6FA}
\definecolor{resultours}{HTML}{ECE6F8}
\definecolor{gainfg}{HTML}{1C7254}

\begin{table}[!b]
\centering
\caption{\textbf{\textit{Per-domain physical validity and held-out generalization.}} We report simulator trajectory error (cm), contact/torque violations, task success, and percentage-point gain $\Delta_{\mathrm{SFT}}$ (pp) over Stage-$1$ SFT across all $5$ ID domains and Held-Out ($n=200$).}
\label{tab:domain_ood_phys}
\vspace{1pt}
\fontencoding{T1}\fontfamily{EBGaramond-TLF}\fontsize{8.1}{9.4}\selectfont
\color{resultink}
\setlength{\tabcolsep}{1.0pt}
\renewcommand{\arraystretch}{1.02}
\setlength{\aboverulesep}{0.9pt}
\setlength{\belowrulesep}{0.9pt}
\begin{tabularx}{\columnwidth}{@{}p{0.355\columnwidth}*{5}{>{\centering\arraybackslash}X}@{}}
\toprule[0.9pt]
\rowcolor{resultheader}
\rule{0pt}{10.0pt}\textnormal{Domain / Split}
 & \textnormal{Succ.$\uparrow$}
 & \textnormal{CF$\uparrow$}
 & \textnormal{Err$\downarrow$}
 & \textnormal{Viol.$\downarrow$}
 & \textnormal{$\Delta_{\mathrm{SFT}}$}\\[-0.4pt]
\midrule[0.55pt]
\rowcolor{resultstripe} Driving (ID) & 86.4 & 90.8 & 4.2 & 2.1\% & \textcolor{gainfg}{+10.8} \\
Manipulation (ID) & 80.2 & 86.5 & 1.8 & 3.4\% & \textcolor{gainfg}{+14.6} \\
\rowcolor{resultstripe} Industrial (ID) & 84.5 & 89.2 & 3.1 & 2.6\% & \textcolor{gainfg}{+11.9} \\
Gaming (ID) & 82.1 & 87.0 & 5.4 & 3.0\% & \textcolor{gainfg}{+12.5} \\
\rowcolor{resultstripe} Aerial Nav.\ (ID) & 81.6 & 86.8 & 6.2 & 2.8\% & \textcolor{gainfg}{+13.2} \\
\midrule[0.55pt]
\rowcolor{resultours}
\rule{0pt}{10.5pt}\textcolor{resultpurple}{Held-Out ($n=200$)}
 & \textcolor{resultpurple}{74.5}
 & \textcolor{resultpurple}{83.4}
 & \textcolor{resultpurple}{4.9}
 & \textcolor{resultpurple}{4.2\%}
 & \textcolor{gainfg}{+15.0} \\[0.6pt]
\bottomrule[0.9pt]
\end{tabularx}
\end{table}
\endgroup

\subsection{Hypothesis 1 on Restart-Free Editing}
\label{sec:exp_h1}

\begingroup
\definecolor{resultink}{HTML}{1E2235}
\definecolor{resultpurple}{HTML}{4A3574}
\definecolor{resultheader}{HTML}{E6E4F2}
\definecolor{resultstripe}{HTML}{F5F6FA}
\definecolor{resultours}{HTML}{ECE6F8}
\definecolor{resultna}{HTML}{8A8FA0}
\definecolor{gainfg}{HTML}{1C7254}

\newcommand{\bestval}[1]{\textbf{#1}}
\newcommand{\naentry}{\textcolor{resultna}{\textendash}}
\newcommand{\resultcategory}[1]{%
  \addlinespace[1.0pt]
  \multicolumn{9}{@{}l}{\rule{0pt}{9.4pt}\textcolor{resultpurple}{\itshape $\blacktriangleright$~#1}}\\[0.3pt]}
\newcommand{\colmetric}[1]{{\fontsize{7.8}{9.0}\selectfont\mbox{#1}}}

\begin{table*}[t]
\centering
\caption{\textbf{\textit{Controlled renderer evaluation on \textsc{PAI-Bench-C} ($1344\times768$, $24$\,fps) separating algorithm and systems stack.}} Bold marks the best value per column. $35$-Step Teacher, SolarRenderer, Streaming-CWM F4, and \textsc{FastCWM-Render} share the MiniMax-H3 Ref2VA checkpoint~\cite{minimax2026h3}, and all $4$-step variants use CFG-distilled $\text{NFE}=1$/step with VRAM reported per-GPU and in total. The TP4+FA3+Tab stack reduces any $4$-step MiniMax-H3 model from $3.93$\,s / $31.5$\,GB to $1.26$\,s / $24.6$\,GB without altering outputs.}
\label{tab:render_bench}
\vspace{1pt}
\fontencoding{T1}\fontfamily{EBGaramond-TLF}\fontsize{7.9}{8.9}\selectfont
\color{resultink}
\setlength{\tabcolsep}{1.4pt}
\renewcommand{\arraystretch}{0.78}
\setlength{\aboverulesep}{0.35pt}
\setlength{\belowrulesep}{0.35pt}
\begin{tabularx}{\textwidth}{@{}p{0.285\textwidth}>{\centering\arraybackslash}p{0.086\textwidth}>{\centering\arraybackslash}p{0.038\textwidth}*{6}{>{\centering\arraybackslash}X}@{}}
\toprule[0.95pt]
\rowcolor{resultheader}
\rule{0pt}{10.5pt}\textnormal{Renderer / Controlled Variant}
 & \textnormal{Regime}
 & \textnormal{Steps}
 & \multicolumn{3}{c}{\textnormal{System Efficiency $\cdot$ H100\,80\,GB}}
 & \multicolumn{3}{c@{}}{\textnormal{Perceptual \& Structural Fidelity}}\\[-0.5pt]
\cmidrule(lr){4-6}\cmidrule(l){7-9}
 & & & \colmetric{Sample/s$\downarrow$} & \colmetric{w/ Dec.$\downarrow$} & \colmetric{VRAM\,(Tot)$\downarrow$}
 & \colmetric{VBench$\uparrow$} & \colmetric{DOVER$\uparrow$} & \colmetric{Edge-F1$\uparrow$}\\[-0.5pt]
\midrule[0.55pt]
\resultcategory{Cross-Backbone Multi-Step \& Few-Step External References}
\rowcolor{resultstripe} Wan2.2-VACE~\cite{wan2025,jiang2025vace} & Multi-Step & 40 & 38.40 & 39.70 & 44.2\,(176.8) & 82.8 & 0.541 & 0.872 \\
HunyuanVideo-Ctrl~\cite{kong2024hunyuanvideo} & Multi-Step & 50 & 51.20 & 52.50 & 56.8\,(227.2) & \bestval{83.4} & 0.544 & 0.879 \\
\rowcolor{resultstripe} Cosmos-Transfer2.5~\cite{cosmostransfer2025} & Multi-Step & 35 & 41.60 & 42.90 & 49.0\,(196.0) & 82.1 & 0.538 & 0.865 \\
CausVid~\cite{yin2025causvid} & 4-Step & 4 & 2.85 & 3.20 & 34.2\,(34.2) & 78.6 & 0.504 & 0.812 \\
\rowcolor{resultstripe} StreamDiffusionV2~\cite{streamdiffusionv2} & 4-Step & 4 & 2.10 & 2.45 & 36.8\,(36.8) & 79.1 & 0.509 & 0.819 \\
Scope-VACE~\cite{scopevace} & 4-Step & 4 & 2.45 & 2.80 & 38.4\,(38.4) & 79.8 & 0.514 & 0.831 \\
\resultcategory{Same-Backbone (MiniMax-H3) Baselines \& Conditioning Controls (Fixed 4-Step Seq)}
\rowcolor{resultstripe} 35-Step Causal DF Teacher~\cite{streamingcwm} & Multi-Step & 35 & 47.90 & 49.19 & 31.5\,(126.0) & 81.9 & 0.535 & 0.858 \\
SolarRenderer Causal~\cite{solarrenderer} & 4-Step Rep & 4 & 3.60 & 3.95 & 71.5\,(286.0) & 80.2 & 0.519 & 0.838 \\
\rowcolor{resultstripe} Streaming-CWM F4 Base~\cite{streamingcwm} & 4-Step Seq & 4 & 3.93 & 4.28 & 31.5\,(126.0) & 80.5 & 0.527 & 0.842 \\
+ Matched-Capacity Conv Control & 4-Step Seq & 4 & 3.93 & 4.28 & 31.5\,(126.0) & 80.7 & 0.529 & 0.846 \\
\rowcolor{resultstripe} + Low-Freq Proxy $p_t^{\mathrm{LF}}$ Only & 4-Step Seq & 4 & 3.93 & 4.28 & 31.5\,(126.0) & 81.3 & 0.534 & 0.850 \\
+ High-Freq Proxy $p_t^{\mathrm{HF}}$ Only & 4-Step Seq & 4 & 3.93 & 4.28 & 31.5\,(126.0) & 81.5 & 0.533 & 0.861 \\
\rowcolor{resultstripe} + Spectral Loss $\mathcal{L}_{\mathrm{LF/HF}}$ Only & 4-Step Seq & 4 & 3.93 & 4.28 & 31.5\,(126.0) & 82.2 & 0.540 & 0.869 \\
+ Full Frequency-Split ($\mathcal{F}_{\mathrm{LF/HF}} + \mathcal{L}_{\mathrm{LF/HF}}$) & 4-Step Seq & 4 & 3.93 & 4.28 & 31.5\,(126.0) & 83.1 & 0.547 & 0.881 \\
\resultcategory{Shared Inference Stack (TP4 + FA3 + AdaLN Tab, 4$\times$H100, applies to any MiniMax-H3 renderer)}
\rowcolor{resultstripe} Streaming-CWM F4 (TP4 + FA3 + Tab) & TP4 + Tab & 4 & 1.26 & 1.61 & 24.6\,(98.4) & 80.5 & 0.527 & 0.842 \\
\addlinespace[1.5pt]
\midrule[0.6pt]
\rowcolor{resultours}
\rule{0pt}{11.5pt}\textcolor{resultpurple}{\textsc{FastCWM-Render} (TP4+FA3+Tab)}
 & TP4 + Tab & 4
 & \bestval{1.26} & \bestval{1.61} & \bestval{24.6\,(98.4)}
 & 83.1 & \bestval{0.547} & \bestval{0.881}\\[1pt]
\addlinespace[1.2pt]
\textcolor{gainfg}{\itshape $\Delta$ vs.\ Streaming-CWM F4 (Same Stack)}
 & &
 & \textcolor{gainfg}{1.00$\times$} & \textcolor{gainfg}{1.00$\times$} & \textcolor{gainfg}{0.0\%}
 & \textcolor{gainfg}{+2.6} & \textcolor{gainfg}{+0.020} & \textcolor{gainfg}{+0.039}\\[0.6pt]
\textcolor{resultpurple}{\itshape $\Delta$ vs.\ SolarRenderer Causal}
 & &
 & \textcolor{resultpurple}{2.86$\times$} & \textcolor{resultpurple}{2.45$\times$} & \textcolor{resultpurple}{$-$65.6\% (Tot)}
 & \textcolor{resultpurple}{+2.9} & \textcolor{resultpurple}{+0.028} & \textcolor{resultpurple}{+0.043}\\[0.5pt]
\bottomrule[0.95pt]
\end{tabularx}
\end{table*}
\endgroup

\noindent\textbf{\textit{End-to-End Comparison and Stepwise Latency Breakdown.}}
\Tabref{tab:main_e2e} compares end-to-end results across \textsc{WBench}, \textsc{WorldModelBench}, and \textsc{FastCWM-Bench}. Pixel-only baselines generate in $8.6$--$11.4$\,s without $3$D state, causing interpenetration and low success ($38.5\%$--$41.2\%$). Offline code pipelines take $96.5$--$194.0$\,s TTFC and recompute full prefixes upon edits. Because Streaming-CWM consumes pre-recorded structure videos without an online code agent, we pair \textsc{FastCWM-Code} with SolarRenderer as the closest same-backbone interactive baseline in \Tabref{tab:main_e2e} ($101.8$\,s TTFC, $97.8$\,s edit restart), while strict same-stack TP4 isolation against Streaming-CWM F4 is reported in \Tabref{tab:render_bench}. \method{} cuts warm TTFC to $4.3$\,s ($38$--$43$\,s cold) and reaches $3.73$\,s to the first edited RGB ($1.85$\,s steady chunk), achieving top WBench/WM-Bench physics and zero-shot gains from RGB anchor $a_0$ alone.

\begin{figure}[t]
  \centering
  \includegraphics[width=\linewidth]{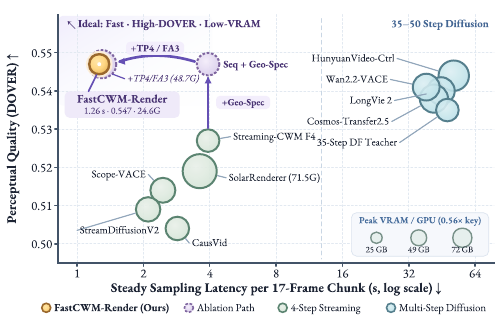}
  \caption{\textbf{\textit{Latency--quality--memory Pareto frontier on \textsc{PAI-Bench-C}.}} Bubble area scales with peak per-GPU VRAM at $1344\times768$ resolution across four H100 $80$\,GB GPUs.}
  \label{fig:render_pareto}
\end{figure}

Because \Tabref{tab:main_e2e} spans differing stacks and hardware, \Tabref{tab:latency_decomp} traces stepwise latency across progressive configurations on the same code policy and MiniMax-H3. Switching from $4$-GPU offline $35$-step diffusion to $1+1$ $4$-step streaming cuts chunk time from $49.19$\,s to $6.84$\,s, delta patches trim emission overhead, KV reuse drops $T_{\mathrm{edit}}^{\mathrm{first}}$ from $41.9$\,s to $7.95$\,s, resident text encoding removes the $36$\,s cold start, and $4$-GPU TP4 + FA3 + AdaLN lookup + sharded VAE reaches $1.85$\,s chunks ($3.73$\,s first edited RGB).

\vspace{0.6pt}
\noindent\textbf{\textit{Sub-Real-Time Pacing, Occlusion Re-ID, and Entity Scaling.}}
At $1344\times768$ and $24$\,fps, each $17$-frame chunk spans $0.71$\,s while renderer-only takes $1.61$\,s ($0.44\times$ real-time, $10.6$\,fps) and full end-to-end takes $1.85$\,s ($0.38\times$, $9.2$\,fps). \method{} is thus \emph{sub-real-time} in playback while maintaining few-second edit responsiveness, accumulating $16.1$\,s / $48.4$\,s / $96.7$\,s / $193.4$\,s of unbuffered lag over $10$--$120$\,s streams, mitigated interactively via a $2$-chunk pre-buffer or $8$\,fps preview playback. Across $2$--$32$\,s occlusions, static sink $a_0$ keeps DINOv2 re-ID at $0.87, 0.81, 0.77, 0.74, 0.71$ (vs.\ $0.85$ in-window), relying on $a_0$ and $p_t$ once the $3.54$\,s KV window evicts transient details. Across $N_{\mathrm{obj}} \in \{2, 5, 10, 20\}$, patches stay at $24, 31, 43, 62$ tokens ($0.22$--$0.44$\,s).

\subsection{Hypothesis 2 on Render-Driven Learning}
\label{sec:exp_h2}

\noindent\textbf{\textit{Equal-Compute Controls and Single-Variable Ablations.}}
\Cref{fig:rsi_progression} and \Tabref{tab:rsi_ablation} evaluate offline policy learning over $3$ seeds ($n=400$ tasks). Zero-shot Qwen3-30B-A3B scores $0.0\%$ due to uncalibrated scale. Stage-$1$ SFT reaches $70.5\pm1.3\%$, and three Render-in-the-Loop rounds ($+320$\,h, $384$\,h total) lift Pass@$1$ to $83.1\pm0.9\%$ at $1.38$\,s, beating Best-of-$8$ ($81.2\pm1.1\%$, $p=0.0070$, $10.5\times$ faster) and \textbf{matched-compute} $384$\,h controls sharing Stage-$1$ ($64$\,h) plus $320$\,h Stage-$2$, Repeated Best-of-N ($78.6\pm1.2\%$) and Full-Trajectory GRPO ($76.4\pm1.5\%$, $p<10^{-4}$).

Clean single-variable ablations isolate each component. Removing the shared kinematic adapter while keeping experts frozen drops success to $72.8\%$, and unfreezing routed experts destabilizes routing ($66.4\%$). Physics-only reward (\emph{w/o} $R_{\mathrm{vis}}$) preserves $87.4\%$ CF yet drops success to $74.0\%$ due to out-of-view drift or $a_0$ mismatch, whereas visual-only reward collapses CF to $69.2\%$. Full-horizon resampling instead of local truncation drops success to $75.2\%$ at $540$\,h, and omitting KL ($\beta=0$) raises variance and lowers success to $80.8\pm1.6\%$. With RGB-only $\hat{s}_0$, \textsc{FastCWM-Code} retains $78.9\%$ success.

\vspace{0.6pt}
\noindent\textbf{\textit{Per-Domain Physical Validity and Held-Out Generalization.}}
\Tabref{tab:domain_ood_phys} breaks down performance per domain using judge-free simulator ground-truth kinematics. Beyond collision avoidance, \method{} maintains low trajectory error ($\Delta x_{\mathrm{sim}} = 1.8$--$6.2$\,cm) and low contact/torque violation rates ($2.1\%$--$3.4\%$), showing that chunk-synchronized patches respect actuator bounds instead of merely avoiding obstacle boxes. Gains over Stage-$1$ SFT are largest in contact-rich manipulation ($+14.6$\,pp) and aerial navigation ($+13.2$\,pp), where minor scale errors grow rapidly without visual feedback. On the Held-Out split ($n=200$, unseen environments, assets, and human-written prompts within the five domains), \method{} raises success by $+15.0$\,pp over Stage-$1$ SFT ($74.5\%$ vs.\ $59.5\%$), confirming generalization across unseen scene configurations.

\subsection{Renderer Conditioning and Systems Stack}
\label{sec:exp_render}

\Tabref{tab:render_bench} and \cref{fig:render_pareto} evaluate rendering on \textsc{PAI-Bench-C}, separating algorithmic conditioning from the systems stack on MiniMax-H3. Under identical $4$-step sequential execution ($3.93$\,s, $31.5$\,GB/GPU), a matched-capacity convolutional proxy control yields negligible gain ($80.5 \to 80.7$ VBench, $0.527 \to 0.529$ DOVER), ruling out channel expansion. By contrast, $\mathcal{F}_{\mathrm{LF}}$ ($0.534$ DOVER) stabilizes global illumination while $\mathcal{F}_{\mathrm{HF}}$ ($0.533$ DOVER) sharpens edges (Edge-F1 $0.861$), and combining $\mathcal{F}_{\mathrm{LF/HF}}$ with $\mathcal{L}_{\mathrm{LF/HF}}$ ($82.2$ VBench alone) reaches $83.1$ VBench, $0.547$ DOVER, and $0.881$ Edge-F1, surpassing the $35$-step teacher ($81.9$ VBench) by removing exposure drift. The TP4+FA3+AdaLN systems stack applies identically to any MiniMax-H3 renderer, reducing latency from $3.93$\,s ($126.0$\,G total) to $1.26$\,s sampling and $1.61$\,s with VAE ($24.6$\,G/GPU, $98.4$\,G total), where \method{} beats Streaming-CWM F4 on the identical stack ($83.1$ vs.\ $80.5$ VBench, $0.547$ vs.\ $0.527$ DOVER) and saves $65.6\%$ total VRAM over SolarRenderer ($98.4$ vs.\ $286.0$\,G). Precomputing the AdaLN table introduces $0.0$ latent discrepancy, RoPE shifting stays below $0.012$ rel-$L_2$, and FP$8$ stalls at $3.94$\,s with $0.39$ drift (\cref{app:protocols}).

\begin{figure*}[t]
  \centering
  \includegraphics[width=\textwidth]{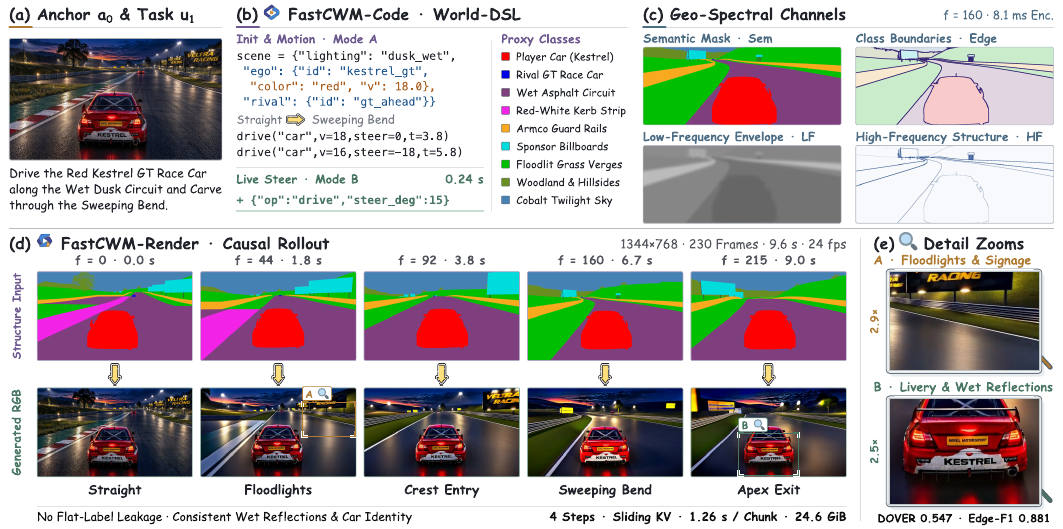}
  \caption{\textbf{\textit{End-to-end glass-box trace on twilight racing ($1344\times768$, $230$ frames, sampled to $f=215$).}} \textbf{(a--b)} Anchor $a_0$ and $u_1$ drive Mode-A primitives and a $0.24$\,s Mode-B steer patch. \textbf{(c)} Frame $160$ structural decomposition runs in $8.1$\,ms without RGB leakage. \textbf{(d--e)} $4$-step causal RGB ($1.26$\,s/chunk, $24.6$\,GiB/GPU) preserves car livery, wet reflections, and floodlit signage in $2.9\times$ and $2.5\times$ zooms.}
  \label{fig:case_study}
\end{figure*}

\subsection{Case Study, Human Study, and Failure Analysis}
\label{sec:exp_case}

\Cref{fig:case_study} traces a $230$-frame ($9.6$\,s) twilight racing rollout sampled to $f=215$. On anchor $a_0$ and prompt $u_1$ (\cref{fig:case_study}a), \textsc{FastCWM-Code} emits Mode-A primitives over $9$ proxy classes for the straightaway ($f=0, 44$) and injects a $0.24$\,s Mode-B $15^\circ$ steer override (\cref{fig:case_study}b). Crucially, \cref{fig:case_study}c splits only the structural proxy in $8.1$\,ms without RGB leakage. Over $f=92$--$215$ (\cref{fig:case_study}d--e), the KV-cached $4$-step stream ($1.26$\,s/chunk, $24.6$\,GiB/GPU) carves the apex while preserving vehicle livery (`Kestrel`), wet-asphalt reflections, and floodlit signage ($2.9\times$, $2.5\times$).

In our blinded A/B study ($30$ rollouts, $15$ raters, \cref{app:protocols}), \method{} wins $78.4\% \pm 5.2\%$ vs.\ SolarRenderer and $81.2\% \pm 4.8\%$ vs.\ Cosmos-Predict overall ($R_{\mathrm{vis}}$ vs.\ human $\rho = 0.84$), with per-criterion win rates of $79.6\% / 82.4\%$ in realism, $76.8\% / 79.1\%$ in smoothness, $78.2\% / 82.8\%$ in physics, and $80.4\% / 82.1\%$ in edit adherence.

\vspace{0.6pt}
\noindent\textbf{\textit{Failure Analysis.}}
Consistent with our diagnostic breakdown in \cref{app:limitations} (\cref{fig:supp_failure}), three concrete boundary cases define current limits. (1) Coarse $336\times192$ upstream semantic masks omit thin articulated parts like feathered wings in Case $34$, causing streaks, while detached floating masks in Case $37$ yield wireframe artifacts. (2) Under unverified open-loop rollouts with ambiguous coarse depth (Case $29$), uphill pillars trigger semantic biome drift from cavern to pine forest by frame $55$. (3) Rapid non-rigid impacts (Case $19$) cause limb blur and cage expansion outside rigid-body $\mathcal{E}$, motivating finer deformable proxies, persistent memory, and tighter geometry-to-pixel coupling.

\section{Conclusion}
\label{sec:conclusion}

We presented \method{}, a chunk-synchronized code world model unifying incremental $3$D reasoning and $4$-step causal video synthesis over shared memory. Pairing incremental code patches with KV-cached rendering cuts edit latency from minutes to $3.73$\,s ($4.3$\,s warm TTFC) without regenerating prior history. Under matched $4$-step execution, frequency-split conditioning gains $+2.6$ VBench and $+0.020$ DOVER over Streaming-CWM F4 at identical cost, while shared TP4+FA3+AdaLN serving cuts total VRAM by $65.6\%$ over SolarRenderer ($98.4$ vs.\ $286.0$\,GB). Chunk-aligned verification enables suffix-only resampling beating matched-compute search and full-trajectory RL on ID tasks and lifting Held-Out success by $+15.0$\,pp over Stage-$1$ SFT, corroborated by simulator kinematics and blinded human wins ($78.4\%$ / $81.2\%$).

Aligning symbolic transitions with causal rendering chunks resolves both edit restarts and step-level credit assignment over one shared-memory interface. Together with \textsc{FastCWM-Bench}, our controlled evaluation separating algorithmic conditioning from shared systems optimizations provides a clean testbed for interactive, physically grounded simulation. Current limits remain the rigid-body World-DSL scope, $0.38\times$ real-time pacing ($0.44\times$ renderer) at $1344\times768$, and detail eviction past $3.54$\,s. Extending the World-DSL to deformable physics, persistent memory beyond $3.54$\,s, systematic ablations on chunk size, KV horizon, and real-image initialization failure rates, and single-GPU streaming remain important future directions.\label{cvpr:main_end}

\section*{LLM Usage Statement}

This work investigates interactive code world models whose symbolic policy builds on the open-weights Qwen3-Coder-30B-A3B backbone~\cite{qwen3coder2025}. During research and benchmark construction, GPT-$6$ was used to generate initial verified teacher rollouts for Stage-$1$ supervised fine-tuning and to provide an external offline code-model baseline, while Claude Fable $5.2$ and open-weights Qwen3-VL~\cite{qwen3vl2025} were used strictly as automated judges under fixed prompts for \textsc{FastCWM-Bench} quality screening. Large language models and AI coding assistants were also used during manuscript preparation for grammar polishing, LaTeX formatting, and figure-generation scripts. All scientific claims, mathematical derivations, experimental evaluations, and final text were independently verified and approved by the authors.

{\small
\bibliographystyle{ieeenat_fullname}
\bibliography{references}
}
\clearpage
\appendix
\setcounter{figure}{0}
\setcounter{table}{0}
\renewcommand{\thefigure}{S\arabic{figure}}
\renewcommand{\thetable}{S\arabic{table}}
\twocolumn[{%
\centering
\Large\textbf{\thetitle}\\
\vspace{0.35em}Supplementary Material \\
\vspace{0.6em}
\begin{minipage}{\textwidth}
\captionsetup{type=table}
\begingroup
\definecolor{resultink}{HTML}{1E2235}
\definecolor{resultpurple}{HTML}{4A3574}
\definecolor{resultheader}{HTML}{E6E4F2}
\definecolor{resultstripe}{HTML}{F5F6FA}
\definecolor{resultours}{HTML}{ECE6F8}
\definecolor{taggoodbg}{HTML}{DFF3EB}
\definecolor{taggoodfg}{HTML}{1B6B4F}
\definecolor{tagturnbg}{HTML}{FDF0DA}
\definecolor{tagturnfg}{HTML}{8A530B}
\definecolor{tagablabg}{HTML}{EFEAF8}
\definecolor{tagablafg}{HTML}{543D9E}
\definecolor{tagpixbg}{HTML}{E8ECF4}
\definecolor{tagpixfg}{HTML}{46526E}

\newcommand{\pill}[3]{{\setlength{\fboxsep}{1.2pt}\colorbox{#1}{\textcolor{#2}{\fontsize{7.2}{8.2}\selectfont\bfseries #3}}}}
\newcommand{\resultcategory}[1]{%
  \addlinespace[1.4pt]
  \multicolumn{6}{@{}l}{\rule{0pt}{9.6pt}\textcolor{resultpurple}{\bfseries\itshape $\blacktriangleright$~#1}}\\[0.4pt]}

\noindent\centering
\captionof{table}{\textbf{\textit{Domain composition, symbolic primitives, and verification protocol of \textsc{FastCWM-Bench}.}} Across $2{,}400$ verified ID instances ($2{,}000$ train, $400$ test) plus $200$ Held-Out tasks, each instance aligns anchor $a_0$ with $17$-frame chunks at $1344\times768$ and $24$\,fps, World-DSL patches, 3D proxies, RGB segments, a counterfactual fork at $t_{\mathrm{edit}}$, six failure probes, and six gates.}
\label{tab:supp_bench}
\vspace{1.5pt}
\fontencoding{T1}\fontfamily{EBGaramond-TLF}\fontsize{8.5}{10.0}\selectfont
\color{resultink}
\setlength{\tabcolsep}{3.0pt}
\renewcommand{\arraystretch}{1.06}
\setlength{\aboverulesep}{1.3pt}
\setlength{\belowrulesep}{1.3pt}
\begin{tabularx}{\textwidth}{@{}>{\raggedright\arraybackslash}p{0.155\textwidth}>{\centering\arraybackslash}p{0.062\textwidth}>{\raggedright\arraybackslash}p{0.185\textwidth}>{\raggedright\arraybackslash}p{0.185\textwidth}>{\centering\arraybackslash}p{0.105\textwidth}>{\raggedright\arraybackslash}X@{}}
\toprule[0.95pt]
\rowcolor{resultheader}
\rule{0pt}{10.2pt}\textbf{Macro Domain}
 & \textbf{Share}
 & \textbf{Open Source Suites}
 & \textbf{World-DSL Primitives}
 & \textbf{Proxies}
 & \textbf{Counterfactual Mid-Stream Edit at $t_{\mathrm{edit}}$}\\[-0.4pt]
\midrule[0.55pt]
\resultcategory{Quad-Modal Interaction Domains $\cdot$ $17$-Frame Causal Chunks at $24$\,fps}
\rowcolor{resultstripe} Autonomous Driving
 & \pill{tagablabg}{tagablafg}{26.5\%}
 & CARLA~\cite{dosovitskiy2017carla}, nuScenes~\cite{caesar2020nuscenes}, SolarRenderer~\cite{solarrenderer}
 & {\ttfamily\fontsize{7.2}{8.6}\selectfont drive, steer\_x, evade, board}
 & Sem / Dep / LF-HF
 & Dynamic lane obstacle incursion, mid-bend steering override, intermediate roadside stop \\
Robotic Manipulation
 & \pill{taggoodbg}{taggoodfg}{22.8\%}
 & ManiSkill3~\cite{tao2024maniskill3}, BridgeData V2~\cite{walke2023bridge}
 & {\ttfamily\fontsize{7.2}{8.6}\selectfont move\_tcp, pick, lower, place}
 & Sem / Dep / Norm
 & Target relocation to alternate tabletop coordinate, distractor avoidance, upright re-orient \\
\rowcolor{resultstripe} Industrial Robotics
 & \pill{tagturnbg}{tagturnfg}{18.4\%}
 & Code2Worlds-2~\cite{code2worlds2}, Blender Suites
 & {\ttfamily\fontsize{7.2}{8.6}\selectfont lift, transport, place, reverse}
 & Clay / Dep / Sem
 & Mid-aisle pallet height adjustment, alternate loading dock assignment, early retraction \\
Interactive Gaming
 & \pill{tagpixbg}{tagpixfg}{16.8\%}
 & SolarRenderer~\cite{solarrenderer}, Isometric 3D Worlds
 & {\ttfamily\fontsize{7.2}{8.6}\selectfont navigate, avoid, reach\_goal}
 & Sem / Norm / Dep
 & Dynamic crate obstruction, goal-pumpkin switch, alternate courtyard corridor routing \\
\rowcolor{resultstripe} Aerial \& 3D Nav.
 & \pill{tagablabg}{tagablafg}{15.5\%}
 & TartanAir~\cite{wang2020tartanair}, Hangar Suites
 & {\ttfamily\fontsize{7.2}{8.6}\selectfont push, open\_door, fly\_through}
 & Clay / Dep / Sem
 & Delayed bulkhead door opening, altitude clearance shift, multi-agent yield before doorway \\
\midrule[0.55pt]
\rowcolor{resultours}
\rule{0pt}{10.6pt}\textcolor{resultpurple}{\bfseries Verification Gates}
 & \pill{taggoodbg}{taggoodfg}{6 Gates}
 & \multicolumn{4}{@{}p{0.760\textwidth}@{}}{DSL Executability $\cdot$ Rigid-Body Collision-Free $\cdot$ Goal Completion $\cdot$ Proxy-RGB Edge-F1 $\cdot$ RAFT Flow Consistency $\cdot$ Edit Fidelity}\\
\rowcolor{resultours}
\textcolor{resultpurple}{\itshape Failure Probes}
 & \pill{tagturnbg}{tagturnfg}{6 Types}
 & \multicolumn{4}{@{}p{0.760\textwidth}@{}}{Rigid Collision $\cdot$ Goal Unreached $\cdot$ Proxy-RGB Misalignment $\cdot$ Mid-Edit Ignored $\cdot$ Temporal Drift $\cdot$ Support Violation}\\[0.5pt]
\bottomrule[0.95pt]
\end{tabularx}
\endgroup

\end{minipage}
\vspace{0.55em}
}]
\label{cvpr:supp_start}
\section{\textsc{FastCWM-Bench} Anatomy and Cases}
\label{app:benchmark}

\begin{figure*}[p]
  \centering
  \includegraphics[width=\textwidth,height=0.90\textheight,keepaspectratio]{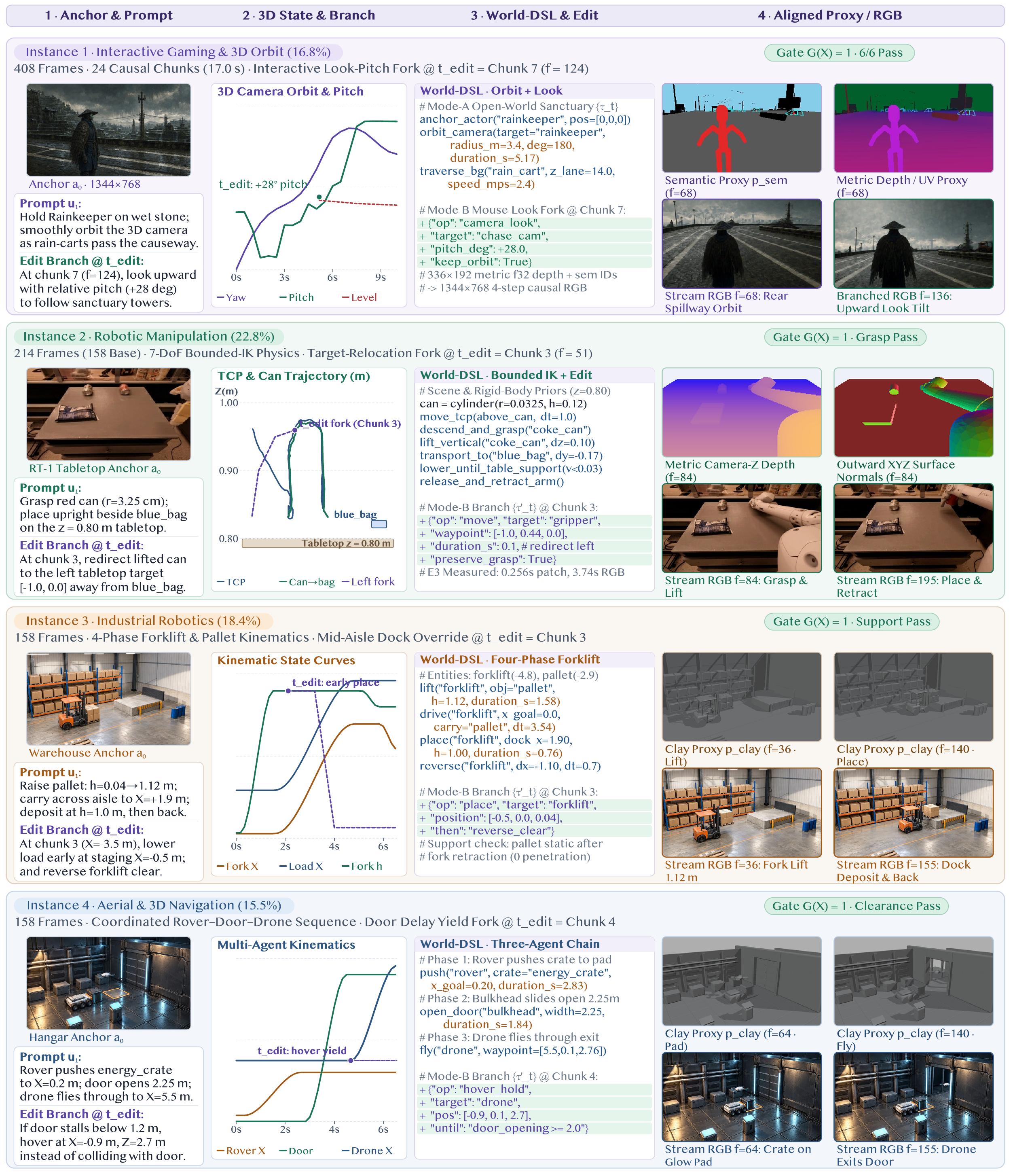}
  \caption{\textbf{\textit{Annotated quad-modal instances and counterfactual $3$D trajectories from \textsc{FastCWM-Bench}.}} Each row dissects one verified instance across four aligned columns, showing opening anchor $a_0$ with primary and mid-stream edit prompts, metric $3$D trajectories with the counterfactual fork at $t_{\mathrm{edit}}$, executable Mode-A World-DSL programs with Mode-B delta patches $\Delta c$, and chunk-aligned geometric proxies alongside target and branched RGB rollouts.}
  \label{fig:supp_bench_instances}
\end{figure*}

\Tabref{tab:supp_bench} and \cref{fig:supp_bench_instances} detail the domain composition, symbolic primitives, proxy channels, counterfactual branches, and verification protocol across the $2{,}400$ verified ID instances of \textsc{FastCWM-Bench} ($2{,}000$ train, $400$ test), complemented by $200$ Held-Out tasks with unseen environments, assets, and prompts. Spanning autonomous driving at $26.5\%$, robotic manipulation at $22.8\%$, industrial robotics at $18.4\%$, interactive gaming at $16.8\%$, and aerial $3$D navigation at $15.5\%$, each quad-modal instance aligns anchor $a_0$ with $17$-frame chunks at $1344\times768$ and $24$\,fps pairing instructions, World-DSL patches, $3$D proxies, and RGB frames with a counterfactual branch at $t_{\mathrm{edit}}$.

To evaluate step-level credit assignment alongside forward synthesis, every positive instance pairs with six negative failure probes covering rigid collision, unreached goal, proxy-to-RGB misalignment, ignored mid-stream edit, temporal drift, and support violation, screened by six cross-family gates combining rigid-body simulation, DINOv2, RAFT optical flow, Edge-F1, and Claude Fable $5.2$ blind scoring. As shown in \cref{fig:supp_bench_instances}, instances span $408$-frame open-world Rainkeeper camera orbit with upward look-pitch overrides, $214$-frame $7$-DoF bounded-IK tabletop pick-and-place with mid-air redirection ($158$-frame base extended to $214$ after edit branching), $4$-phase warehouse pallet handling, and $3$-agent rover-door-drone coordination.

\section{Multi-Domain and Open-World Rollouts}
\label{app:gallery}

\begin{figure*}[p]
  \centering
  \includegraphics[width=\textwidth,height=0.92\textheight,keepaspectratio]{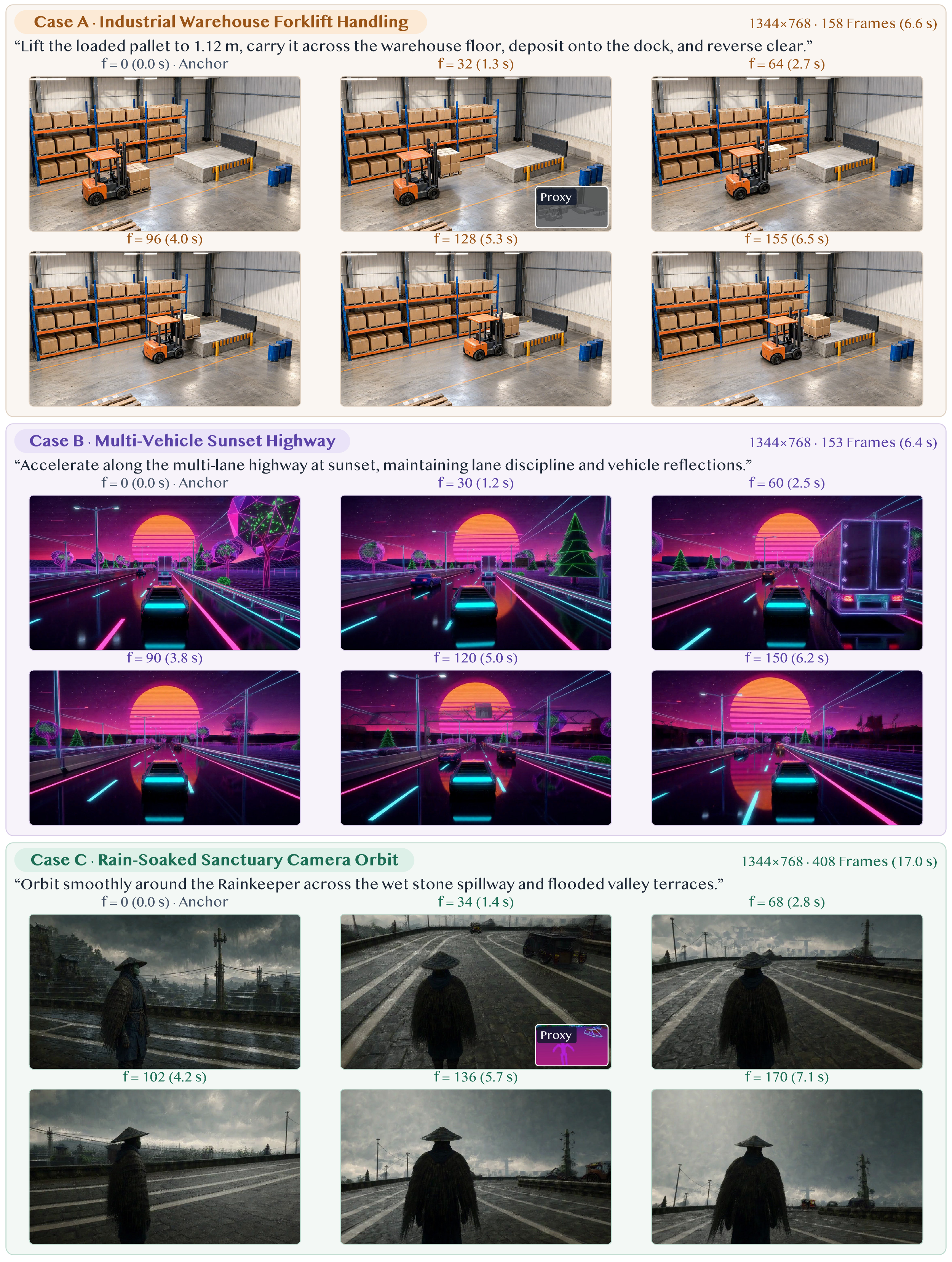}
  \caption{\textbf{\textit{Multi-domain generated video rollouts at $1344\times768$ resolution, Part I.}} Progressive $4$-step causal streaming sequences across industrial warehouse forklift handling over $158$ frames and $6.6$\,s, multi-vehicle sunset highway driving over $153$ frames and $6.4$\,s, and rain-soaked sanctuary camera orbit around the Rainkeeper over $408$ frames and $17.0$\,s spanning $24$ consecutive causal chunks. Corner insets illustrate intermediate geometric control proxies.}
  \label{fig:supp_gallery_1}
\end{figure*}

\begin{figure*}[p]
  \centering
  \includegraphics[width=\textwidth,height=0.92\textheight,keepaspectratio]{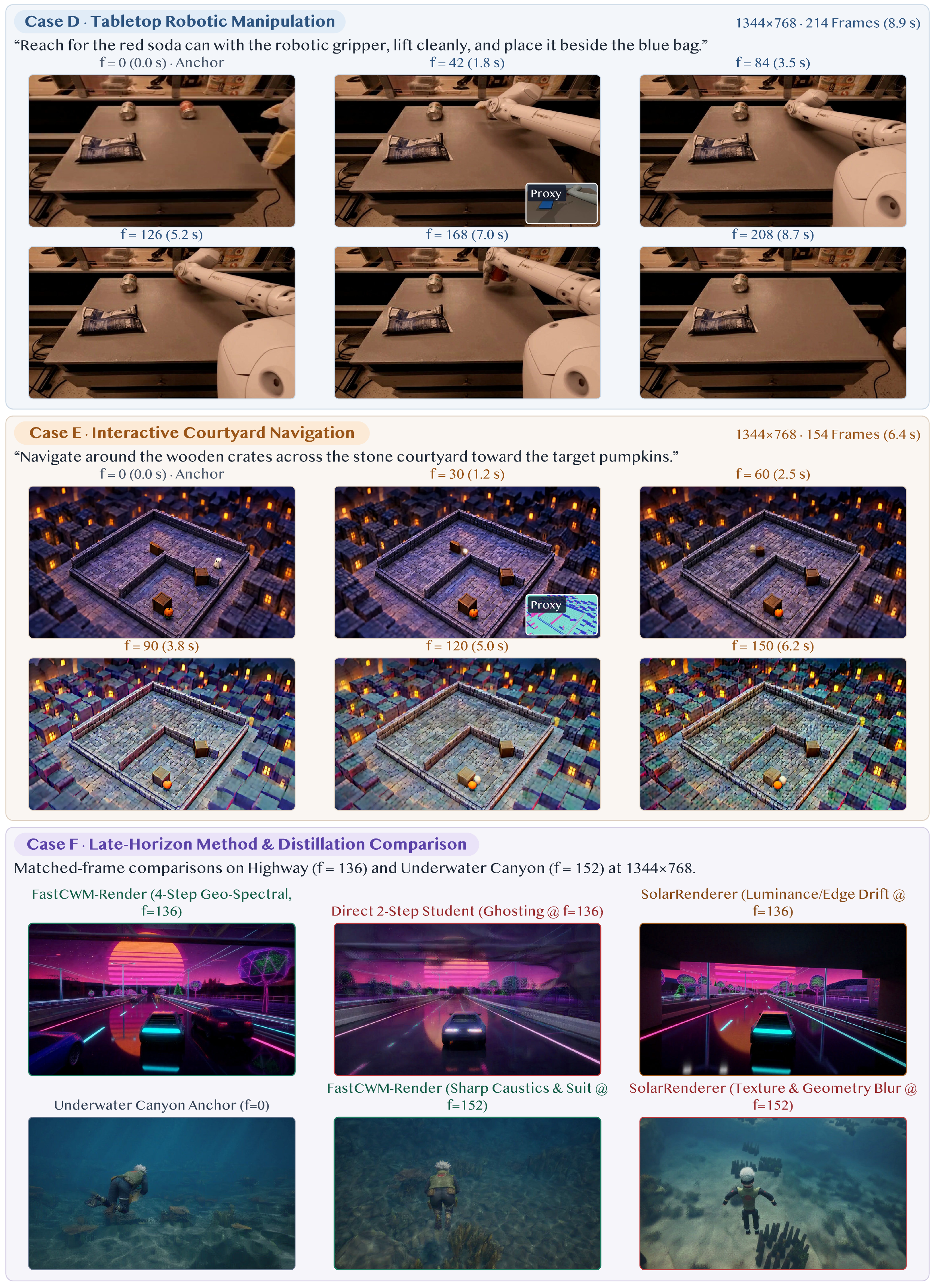}
  \caption{\textbf{\textit{Multi-domain generated video rollouts and matched-frame renderer comparisons at $1344\times768$ resolution, Part II.}} Top and middle panels show $7$-DoF tabletop robotic manipulation over $214$ frames and $8.9$\,s and interactive courtyard navigation over $154$ frames and $6.4$\,s. Bottom panel compares \textsc{FastCWM-Render} against direct $2$-step sampling and SolarRenderer at matched late-horizon timestamps on highway frame $136$ and underwater canyon frame $152$.}
  \label{fig:supp_gallery_2}
\end{figure*}

\begin{figure*}[p]
  \centering
  \includegraphics[width=\textwidth,height=0.92\textheight,keepaspectratio]{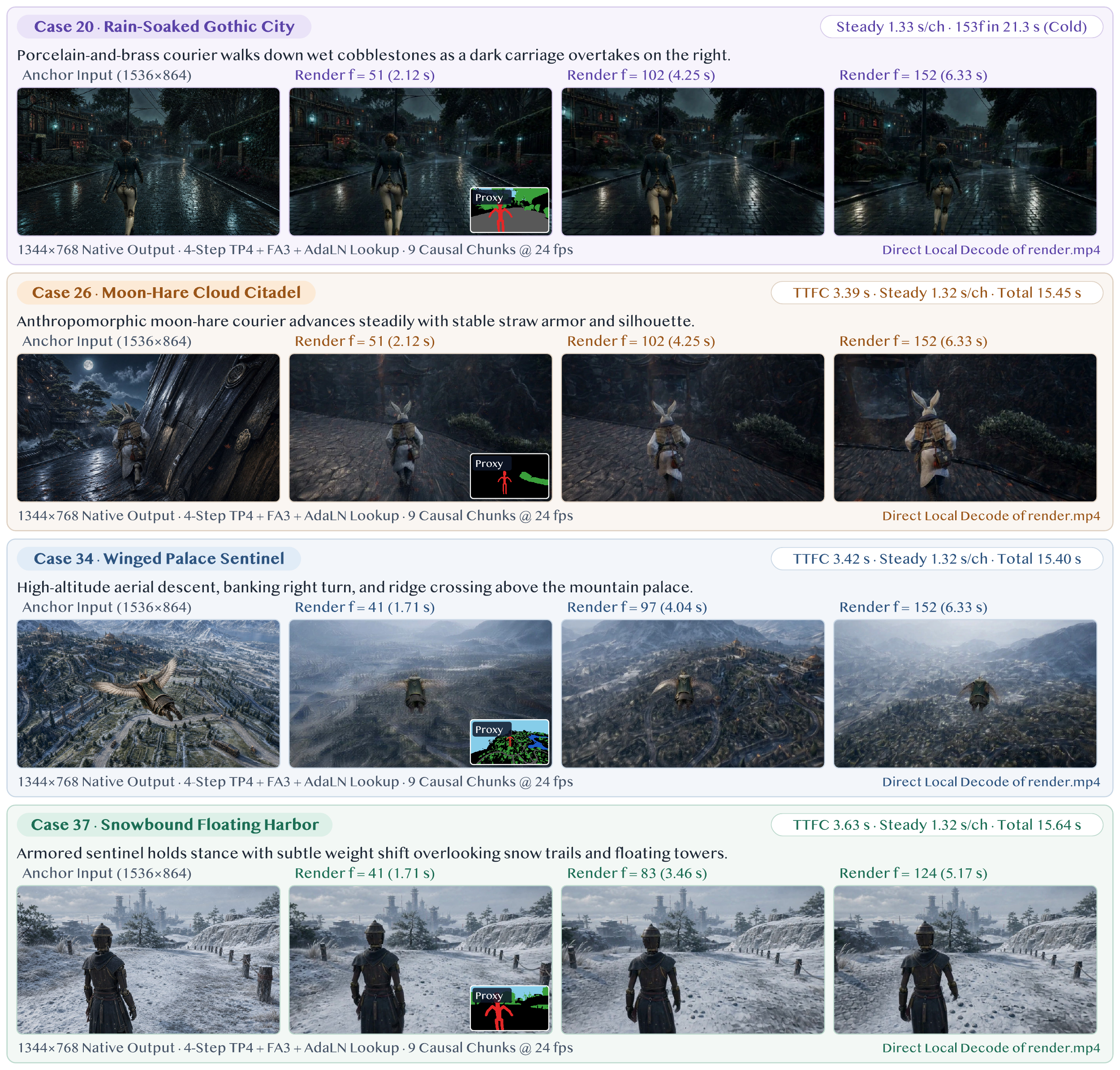}
  \caption{\textbf{\textit{Renderer-only open-world $153$-frame rollouts synthesized by our $4$-step TP$4$, FA$3$, and AdaLN-table stack at $1344\times768$ and $24$\,fps.}} Driven by externally supplied $336\times192$ semantic and depth proxies, warm resident serving reaches $3.39$--$3.63$\,s TTFC ($21.3$\,s cold in Case $20$), $1.32$\,s mean steady sampling per $17$-frame chunk, and $15.40$--$15.64$\,s total generation across Rain-Soaked Gothic City, Moon-Hare Cloud Citadel, Winged Palace Sentinel, and Snowbound Floating Harbor.}
  \label{fig:supp_openworld}
\end{figure*}

\Cref{fig:supp_gallery_1}, \cref{fig:supp_gallery_2}, and \cref{fig:supp_openworld} present $1344\times768$ rollouts at $24$\,fps across embodied tasks and open-world scenes. Over warehouse pallet transport ($158$ frames, $6.6$\,s), sunset highway driving ($6.4$\,s), rain-soaked Rainkeeper camera orbit ($408$ frames, $17.0$\,s, $24$ chunks), tabletop pick-and-place ($8.9$\,s), and courtyard navigation ($6.4$\,s), \method{} preserves rigid-body geometry, reflections, and identity, while bottom comparisons in \cref{fig:supp_gallery_2} confirm sharp boundaries free from $2$-step ghosting or SolarRenderer luminance fade.

\Cref{fig:supp_openworld} evaluates \textbf{renderer-only generalization} of our $4$-step TP$4$, FA$3$, and AdaLN stack on $153$-frame clips using external $336\times192$ semantic and depth proxies (outside the rigid-body World-DSL scope of \textsc{FastCWM-Code}). Warm serving delivers first RGB in $3.39$--$3.63$\,s ($21.3$\,s cold in Case $20$), $1.32$\,s steady sampling ($1.71$\,s w/\,VAE), and $15.40$--$15.64$\,s total across Gothic streets, cloud citadels, aerial banking, and snow harbors.

\clearpage
\twocolumn[{%
\centering
\includegraphics[width=\textwidth]{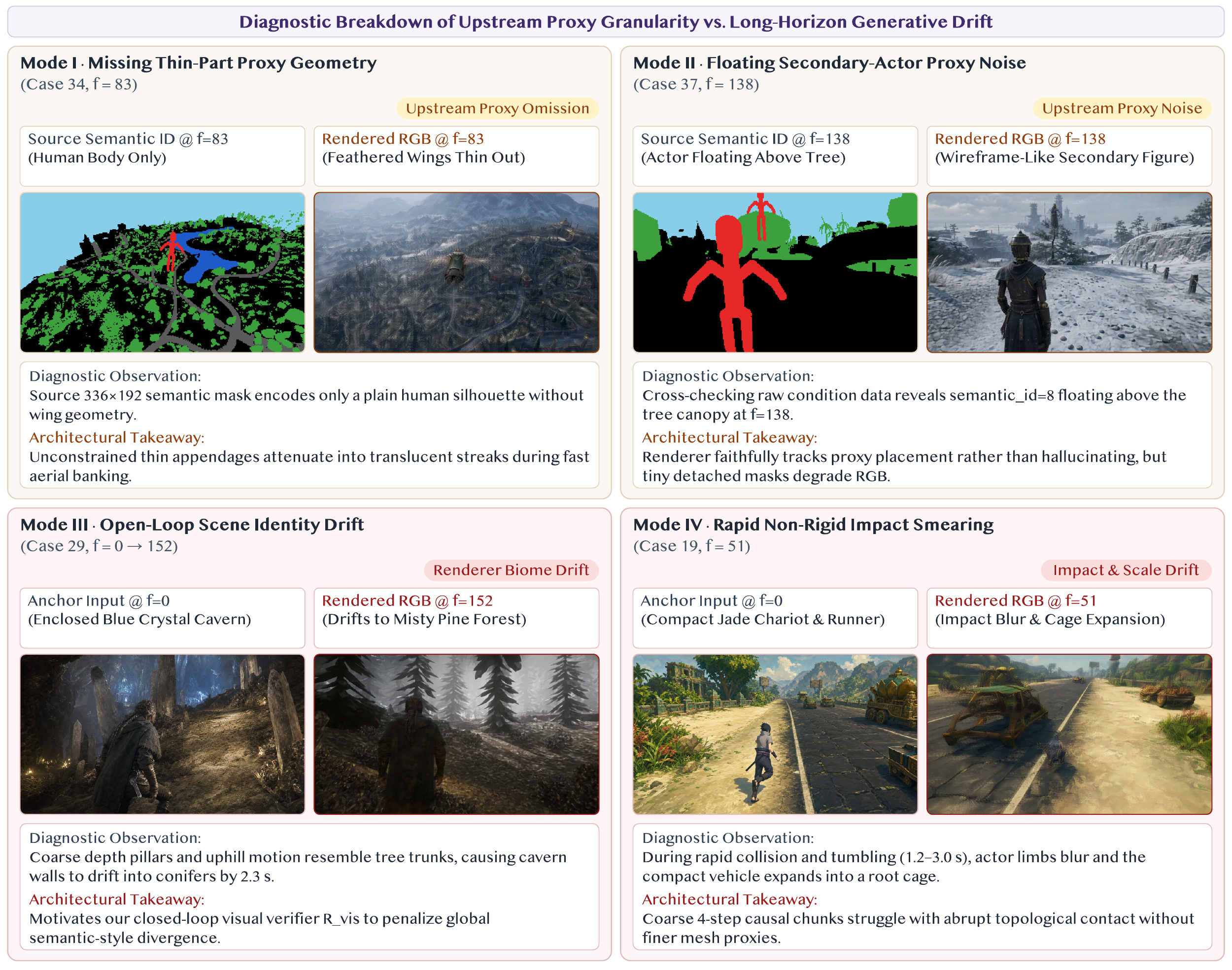}
\captionsetup{hypcap=false}
\captionof{figure}{\textbf{\textit{Diagnostic analysis of boundary conditions and failure modes on $153$-frame open-world rollouts.}} Upper panels isolate upstream $336\times192$ proxy granularity limits in Case $34$ ($f=83$) and Case $37$ ($f=138$), while lower panels show open-loop scene identity drift in Case $29$ and non-rigid impact smearing in Case $19$, motivating closed-loop visual verification $R_{\mathrm{vis}}$ and local chunk repair.}
\label{fig:supp_failure}
\vspace{0.9em}
}]

\section{Boundary Conditions and Failure Cases}
\label{app:limitations}

\Cref{fig:supp_failure} provides a transparent diagnostic breakdown separating upstream proxy limitations from open-loop generative drift across native $1344\times768$ rollouts. First, when coarse $336\times192$ semantic masks omit thin articulated geometry such as feathered wings in Case $34$ at frame $83$ or contain detached floating secondary-actor masks in Case $37$ at frame $138$, the renderer faithfully respects spatial proxy placement yet renders unconstrained appendages or noisy masks as translucent or wireframe-like streaks, motivating richer clay and high-frequency edge conditioning.

Second, under open-loop rollouts without closed-loop verification, cylindrical depth pillars in Case $29$ drift from an enclosed crystal cavern into a misty pine forest by frame $55$, whereas high-velocity non-rigid collisions in Case $19$ induce limb smearing and vehicle cage expansion. Crucially, these failure modes validate the necessity of our visual-semantic reward $R_{\mathrm{vis}}$ conditioned on $\hat{x}_t$, $p_t$, and $a_0$ alongside localized suffix truncation in Render-in-the-Loop learning to detect semantic-style divergence and resample defective chunks before errors accumulate.

\section{Implementation and Evaluation Protocols}
\label{app:protocols}

\begin{figure}[t]
  \centering
  \includegraphics[width=\linewidth]{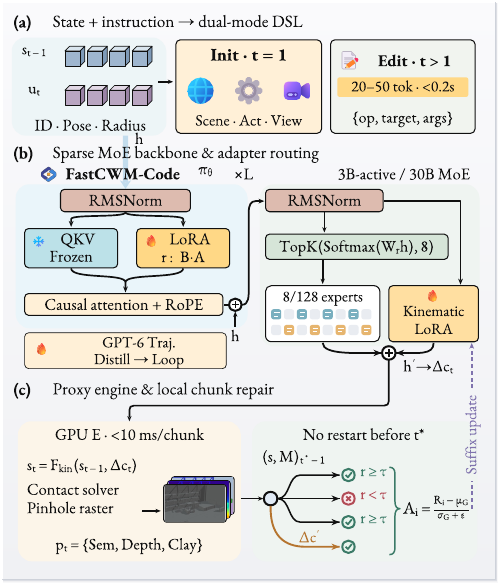}
  \caption{\textbf{\textit{Architecture of \textsc{FastCWM-Code}.}} \textbf{(a)} State and instruction tokens drive dual-mode World-DSL synthesis. \textbf{(b)} Attention LoRA pairs with frozen MoE experts and a shared kinematic adapter. \textbf{(c)} GPU kinematics project structural proxies while failed chunks resample locally without prefix restarts.}
  \label{fig:code_arch}
\end{figure}

\noindent\textbf{\textit{MoE Adapter Training and Systems Verification.}}
For \textsc{FastCWM-Code} (\cref{fig:code_arch}), Qwen3-Coder-30B-A3B ($128$ experts, Top-$8$) freezes all base weights and router gates while optimizing rank-$16$ attention LoRA plus the shared dense residual $B_{\mathrm{st}}A_{\mathrm{st}}$ (rank $16$). On the $4\times$H100 renderer stack, precomputing AdaLN shifts for the $4$ distilled noise levels yields $0.0$ latent discrepancy, RoPE shifting $\tilde{K}_\tau = \mathrm{RoPE}(K_\tau, -\Delta_{\mathrm{span}})$ keeps relative $L_2$ discrepancy below $0.012$ against full re-encoding within the $3.54$\,s window, TP4+FA3 without AdaLN lookup runs at $1.30$\,s sampling ($1.65$\,s w/\,VAE, $48.7$\,GB/GPU) before adding the lookup table ($1.26$\,s, $24.6$\,GB/GPU), and FP8 quantization stalls at $3.94$\,s with $0.39$ drift.

\vspace{2pt}
\noindent\textbf{\textit{Monocular RGB Initialization $\mathcal{P}_{\mathrm{init}}(a_0, u_1)$.}}
When ground-truth simulator coordinates $s_0$ are unavailable (e.g., on \textsc{WBench} and \textsc{WorldModelBench}), $\mathcal{P}_{\mathrm{init}}$ lifts $a_0$ in $0.18$\,s via three steps. First, noun phrases from $u_1$ prompt \textsc{SAM~2}~\cite{ravi2024sam2} for masks $\{M_j\}$. Second, Video Depth Anything~\cite{chen2025videodepthanything} estimates metric depth $D_0$, back-projected via nominal pinhole intrinsics into per-instance clouds. Third, GPU RANSAC/PCA fits oriented boxes or upright cylinders (center, yaw, extents, or $r,h$) under ground support, setting articulated links to neutral pose.

\vspace{2pt}
\noindent\textbf{\textit{Half-Resolution Preview Consistency and Backbone.}}
To accelerate Stage-2 rollout verification, $R_{\mathrm{vis}}$ evaluates $672\times384$ previews generated with RoPE spatial stride rescaling at $2.8\times$ lower cost than native $1344\times768$, and across $100$ paired rollouts, half- and full-resolution $R_{\mathrm{vis}}$ rankings achieve Spearman $\rho=0.94$. Across rendering baselines, MiniMax-H3 Ref2VA~\cite{minimax2026h3} ($50$-layer, $56$-head reference-conditioned video DiT) serves as the identical shared base checkpoint for the $35$-Step Teacher, SolarRenderer~\cite{solarrenderer}, Streaming-CWM F4~\cite{streamingcwm}, and \textsc{FastCWM-Render}.

\vspace{2pt}
\noindent\textbf{\textit{Statistical Significance Protocol.}}
For \Tabref{tab:rsi_ablation} ($n=400$ test tasks, $3$ seeds), each task's binary success indicator is first averaged across the $3$ random seeds to yield a single paired observation per task ($n=400$ independent task units), preventing cross-seed pseudoreplication. Two-sided paired $t$-tests over these $400$ task-level means yield $+1.9$\,pp ($95\%$ CI $[+0.5, +3.3]$\,pp, $t=2.71$, $p=0.0070$) over Best-of-$8$ and $+6.7$\,pp ($95\%$ CI $[+4.7, +8.7]$\,pp, $t=6.70$, $p<10^{-4}$) over Full-Trajectory GRPO.

\vspace{2pt}
\noindent\textbf{\textit{Physical Validity Metrics and Simulators.}}
In \Tabref{tab:domain_ood_phys}, \textbf{Err} ($\mathrm{cm}$) measures mean $3$D Euclidean trajectory error over all executed rollout frames $t \in \{1,\dots,T\}$ against domain simulator ground truth on the primary controlled entity (ego chassis in Driving, gripper TCP and manipulated object centroid in Manipulation, forklift tines and pallet centroid in Industrial, and agent or drone root in Gaming and Aerial Navigation). \textbf{Viol.} ($\%$) reports the percentage of chunk transitions across each split that incur at least one physical violation, defined as (1) bounding-primitive or mesh interpenetration $>1.0$\,cm, (2) unsupported support or ground-plane penetration $>1.0$\,cm, or (3) kinematic actuator and torque limit exceedance obtained by finite-difference differentiation and inverse dynamics of World-DSL pose trajectories against joint-torque, lateral-acceleration, and bank-angle bounds in CARLA/nuScenes (Driving), ManiSkill3 (Manipulation), and $\mathcal{E}$ (Industrial, Gaming, Aerial).

\vspace{2pt}
\noindent\textbf{\textit{Blinded Human Evaluation Protocol.}}
We conduct a forced-choice A/B user study across $30$ multi-turn clips ($6$ per macro domain, matched seeds and edit timestamps) judged by $15$ evaluators in randomized side-by-side layout. Evaluators score four criteria without knowing method identity, namely (i) \emph{Visual Realism} ($79.6\%$ vs.\ SolarRenderer, $82.4\%$ vs.\ Cosmos-Predict), (ii) \emph{Temporal Smoothness} ($76.8\%$ / $79.1\%$), (iii) \emph{Physical Plausibility} ($78.2\%$ / $82.8\%$), and (iv) \emph{Mid-Stream Edit Adherence} ($80.4\%$ / $82.1\%$), plus an independently elicited overall preference vote yielding win rates of $78.4\%\pm5.2\%$ and $81.2\%\pm4.8\%$ ($95\%$ CI), correlating with $R_{\mathrm{vis}}$ at Spearman $\rho=0.84$.

\end{document}